\documentclass[11pt,letterpaper]{article}

\usepackage[top=0.76in,bottom=0.76in,left=0.90in,right=0.90in]{geometry}
\usepackage[T1]{fontenc}
\usepackage[utf8]{inputenc}
\usepackage{times}
\usepackage{amsmath,amssymb,amsthm}
\usepackage{graphicx}
\usepackage{booktabs}
\usepackage{multirow}
\usepackage{array}
\usepackage{xcolor}
\usepackage{microtype}
\usepackage{enumitem}
\usepackage[numbers,sort&compress]{natbib}
\usepackage[colorlinks=true,linkcolor=navyaccent,citecolor=navyaccent,urlcolor=navyaccent]{hyperref}
\usepackage[font=small,labelfont=bf]{caption}
\usepackage{fancyhdr}
\usepackage{tikz}

\definecolor{navyaccent}{RGB}{24,62,110}
\definecolor{hwRed}{HTML}{CF0A2C}
\definecolor{hwRedDark}{HTML}{9E0822}
\definecolor{hwRedSoft}{HTML}{FDF3F5}
\definecolor{hwRedBorder}{HTML}{DF8F9E}
\definecolor{hwSlate}{HTML}{1E293B}
\definecolor{hwMuted}{HTML}{64748B}
\definecolor{boxbg}{RGB}{244,247,252}
\definecolor{boxborder}{RGB}{185,204,228}

\newcommand{\coverTitle}{\fontfamily{phv}\fontseries{b}\fontshape{n}\fontsize{17.5pt}{\baselineskip}\selectfont}
\newcommand{\coverSub}{\fontfamily{phv}\fontseries{b}\fontshape{n}\fontsize{13.0pt}{\baselineskip}\selectfont}
\newcommand{\coverMeta}{\fontfamily{phv}\fontseries{m}\fontshape{n}\fontsize{9.2pt}{\baselineskip}\selectfont}

\selectfont
\newcommand{\pio}{\pi_0}
\newcommand{\piof}{\pi_{0.5}}
\newcommand{\oft}{\text{OpenVLA-OFT}}
\newcommand{\pp}{\,\text{pp}}

\newcommand{\R}{\mathbb{R}}
\newcommand{\E}{\mathbb{E}}
\newcommand{\ind}[1]{\mathbb{I}\!\left\{#1\right\}}

\hypersetup{
  pdftitle={Knowing When to Stop: Risk-Controlled Internal Stopping for Vision-Language-Action Policies},
  pdfauthor={Zerui Yang, Quan Xue, Weikang Guo, Haolin Ruan, Chaorui Zhang, Xiyuan Wang, Xueyan Niu, Guangcheng Song, Weixi Zhang, Wei Han, Bo Bai}
}

\begin{document}

\thispagestyle{plain}
\vspace*{-3.0em}

\noindent
\begin{minipage}[b]{0.45\linewidth}
  \includegraphics[height=0.86cm]{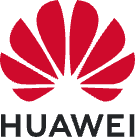}
\end{minipage}\hfill
\begin{minipage}[b]{0.50\linewidth}
  \raggedleft
  {\coverMeta\textcolor{hwMuted}{Technical Report \ $\cdot$ \ December 2026}}\\[1pt]
\end{minipage}
\vspace{2.5pt}
{\color{hwSlate}\hrule height 0.9pt}

\vspace{6pt}
{\centering
  {\coverTitle\textcolor{hwSlate}{Knowing When to Stop:}}\\[2pt]
  {\coverSub\textcolor{hwSlate}{Risk-Controlled Internal Stopping for Vision--Language--Action Policies}}\\[5pt]
  {\fontsize{9.3}{11.2}\selectfont\textcolor{hwSlate}{%
    \textbf{Zerui Yang}$^{\ast}$, \textbf{Quan Xue}, \textbf{Weikang Guo}, \textbf{Haolin Ruan}, \textbf{Chaorui Zhang}, \textbf{Xiyuan Wang},\\[1pt]
    \textbf{Xueyan Niu}, \textbf{Guangcheng Song}, \textbf{Weixi Zhang}, \textbf{Wei Han}, \textbf{Bo Bai}\\[2.5pt]
    Huawei Technologies Ltd., Theory Lab\\[1.5pt]
    {\footnotesize\textcolor{hwMuted}{$^{\ast}$Corresponding author: \texttt{richard.yangpolyu@gmail.com}}}%
  }}\par
}
\vspace{5pt}

\noindent
\begin{tikzpicture}
 \node[
 draw=hwRedBorder,
 fill=hwRedSoft,
 rounded corners=7pt,
 line width=0.95pt,
 inner xsep=11pt,
 inner ysep=5.5pt,
 text width=\dimexpr\linewidth-22pt-1.9pt\relax,
 align=justify
 ] (absbox) {%
 {\fontsize{8.5}{10.0}\selectfont\setlength{\parskip}{2.2pt}
 \noindent\textbf{\textcolor{hwRedDark}{Abstract.}}\; A robot policy can solve a task and then undo its own work. Standard benchmarks hide this failure by stopping an episode the instant a simulator success rule turns true. Once that oracle stop is removed across 90 tasks and four Vision--Language--Action (VLA) policies ($\piof$, $\pio$, deterministic $\oft$ on LIBERO; SmolVLA on Meta-World MT50), every model exhibits \emph{post-success regression}: SmolVLA loses $25.8$ percentage points (pp) already within the standard budget ($1H$: $52.6\% \to 26.8\%$, including $22.8\pp$ across 38 persistent-state tasks), and all three LIBERO policies lose $12.0\pp$--$15.1\pp$ at $2H$, with brief ($<10$-step) flickers explaining only $1\%$--$6\%$.

We argue that a robot should predict whether stopping will \emph{preserve} physical success, rather than whether the task currently appears solved, and we study both frozen inference-time stopping and training-time policy internalization. For frozen VLAs, we tap hidden states already computed during action generation (zero extra Transformer FLOPs, $<0.1\text{\,ms}$ CPU), train a lightweight stop head ($T_{\text{con}}$) on \emph{30-step physical freeze-and-hold outcomes}, and calibrate thresholds via Learn-then-Test (LTT, $\alpha{=}0.05$). At standard $1H$, live $T_{\text{con}}$ lifts Meta-World post-hold success from $26.5\%$ to $35.6\%$ ($+9.1\pp$, $92$ rescues for $1$ harm, $-20.3\%$ wall-clock) under conservative calibration ($L_{\text{con}}$) and to $39.8\%$ ($+13.3\pp$, $-32.2\%$ wall-clock; $+15.3\pp$ at $2H$) under counterfactual-harm calibration ($L_{\text{harm}}$), while frozen stop heads cut LIBERO $1H$ wall-clock time by $29.9\%$--$35.8\%$ ($+0.9\pp$--$+3.5\pp$) and prevent $2H$--$3H$ degradation. Controlled ablations isolate gains of physical hold labels over instantaneous predicates on dynamic Meta-World tasks ($10.1\times$ larger displacement on unsettled contacts; $+1.1\pp$--$+1.2\pp$ at matched $5\%$ risk across 15 repeats), separate native VLA latents from task-ID/time shortcuts and cosine memory banks, and demonstrate branch-free 27B VLM distillation on LIBERO ($+5.5\pp$--$+6.5\pp$ at $<0.1\text{\,ms}$).

On the training side, we show how to internalize stopping directly into VLA policy weights without degrading pre-goal capability. Uncovering a sharp label-timing asymmetry ($-26.8\pp$ at $-20$ steps vs.\ $-0.5\pp$ at $+40$ steps), we introduce \emph{three-segment teacher-action anchoring} with $+40$-step delayed holds (restoring $\pio$ retention along $626{\to}653{\to}693/800$), \emph{oracle-free distilled stop training} from $T_{\text{con}}$ and a 27B VLM, and \emph{hysteresis LTT} that rescues jointly trained termination heads ($-7.4\pp \to +10.5\pp$). Anchored LoRA internalizes monitor-free, horizon-agnostic stopping on LIBERO ($+8.4\pp$--$+9.6\pp$ at $3H$), and both lines compose synergistically: mounting frozen base stop heads zero-shot onto stop-tuned checkpoints adds $+3.0\pp$--$+15.0\pp$ on \texttt{libero\_10} while cutting $18\%$--$56\%$ wall-clock time.

 \vspace{3pt}
 {\color{hwRedBorder!70}\hrule height 0.5pt}
 \vspace{3pt}
 \noindent
 \begin{minipage}[c]{0.84\linewidth}
 \scriptsize
 \textbf{\textcolor{hwRedDark}{Benchmarks:}}\; LIBERO (40 tasks, $\piof/\pio/\oft$) $\cdot$ Meta-World MT50 (50 tasks, SmolVLA)\\
 \textbf{\textcolor{hwRedDark}{Runtime Cost:}}\; 0 extra Transformer FLOPs ($<0.1\text{\,ms}$ CPU) $\cdot$ $-20\%$ to $-38\%$ rollout wall-clock
 \end{minipage}\hfill
 \begin{minipage}[c]{0.14\linewidth}
 \raggedleft
 \includegraphics[height=0.58cm]{figures/huawei_logo.png}
 \end{minipage}
 \par}%
 };
\end{tikzpicture}

\vspace{4pt}
\noindent
\begin{minipage}{\textwidth}
  \centering
  \includegraphics[width=0.84\textwidth]{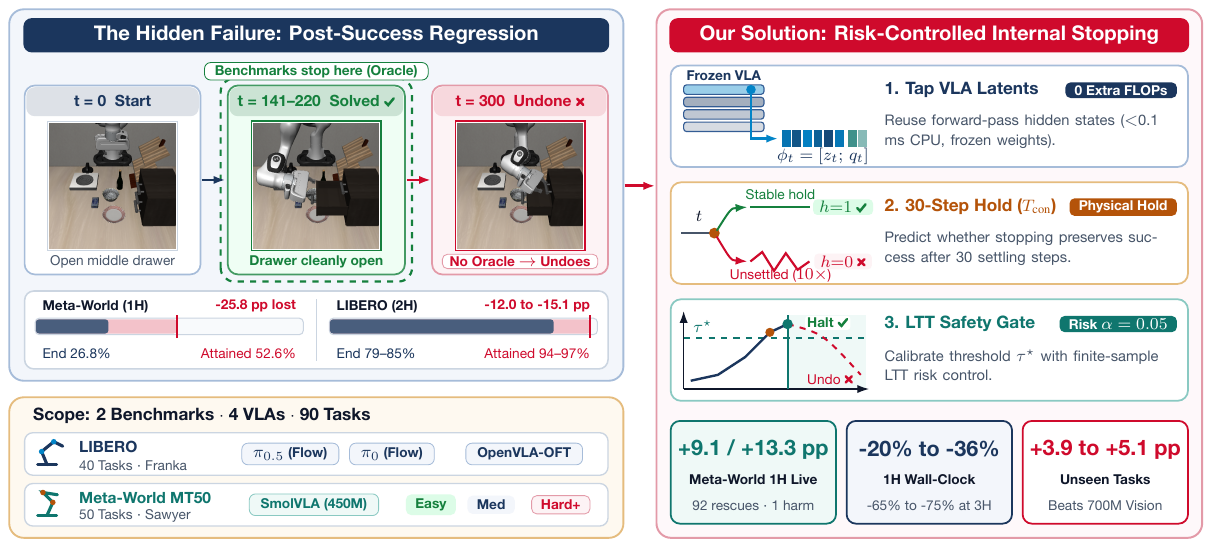}\par
  \vspace{-0.25em}
  {\footnotesize\captionof{figure}{\textbf{Post-success regression and risk-controlled autonomous stopping.} \textbf{Left:} Without a simulator oracle stop, pretrained VLAs across 90 LIBERO and Meta-World tasks undo completed work ($-12.0\pp$--$15.1\pp$ LIBERO $2H$; $-25.8\pp$ Meta-World $1H$, including $-22.8\pp$ across 38 persistent-state tasks). \textbf{Right:} Reusing native VLA latents (zero extra Transformer FLOPs) with 30-step physical hold supervision ($T_{\text{con}}$) and LTT ($\alpha{=}0.05$) enables calibrated closed-loop stopping alongside three-segment teacher-anchored policy internalization and zero-shot dual-line composition.}\label{fig:hero}}
\end{minipage}

\clearpage
{\small\setlength{\parskip}{1pt}\tableofcontents}
\vspace{0.6em}
\hrule
\clearpage

\section{Introduction}
\label{sec:intro}

Imagine asking a home robot to open the middle drawer of a cabinet. The robot grasps the handle, pulls the drawer open at step 141, and keeps it cleanly open through step 220. Then, because nothing tells the policy that its job is finished, the arm keeps moving and pushes the drawer shut again by step 300 (Figure~\ref{fig:hero}, left).

In most robotic manipulation benchmarks~\cite{libero,metaworld}, that robot receives full credit. After every control step, the simulator checks a privileged ground-truth success rule (called a \emph{success predicate}) and terminates the episode the instant it turns true. Outside benchmark evaluation, however, a robot has no simulator oracle telling it when to stop. Worse, imitation-learning demonstrations almost always end at the exact moment the goal is reached, so behavior-cloned policies~\cite{pomerleau1989alvinn,ross2011dagger} rarely observe post-completion states during training. Once execution continues past success, the policy enters out-of-distribution states and can undo what it just accomplished. We call this failure mode \emph{post-success regression}.

\begin{figure}[t]
 \centering
 \includegraphics[width=\textwidth]{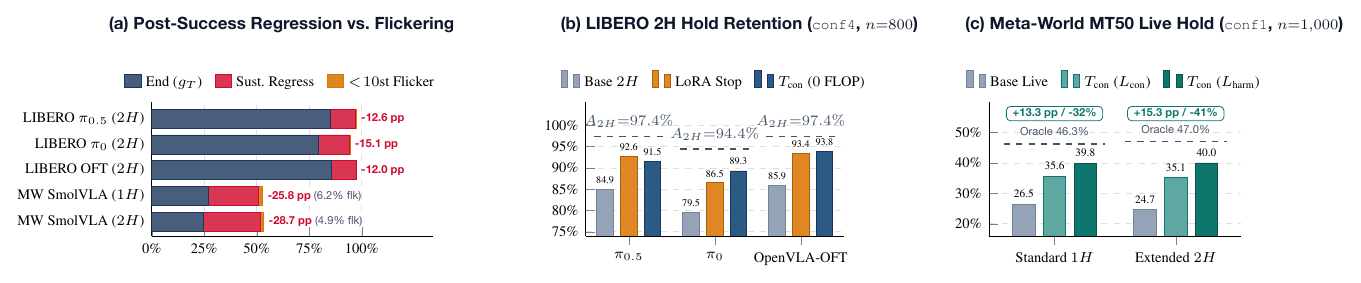}
 \caption{\textbf{Cross-benchmark post-success regression and zero-extra-Transformer-FLOP recovery across four VLAs.} \textbf{(a)} Post-success regression vs.\ brief ($<10$-step) predicate flickering across all four VLAs ($12.0\pp$--$15.1\pp$ native loss on LIBERO $2H$; $25.8\pp$ already within the standard $1H$ budget and $28.7\pp$ at $2H$ on Meta-World MT50, with brief flickers explaining only $1\%$--$6\%$). \textbf{(b)} On the LIBERO primary split ($n{=}800$, unified 30-step hold), frozen $T_{\text{con}}$ recovers $+6.6\pp$--$+9.8\pp$ at $2H$ without changing policy weights. \textbf{(c)} On Meta-World MT50 ($n{=}1{,}000$ live), $T_{\text{con}}$ lifts post-hold success from $26.5\%$ to $35.6\%$ (conservative calibration, $1$ harm) and $39.8\%$ (counterfactual-harm calibration, $-32\%$ wall-clock) at standard $1H$, and from $24.7\%$ to $40.0\%$ ($-41\%$ wall-clock) at $2H$.}
 \label{fig:overview}
\end{figure}

To measure how widespread this failure is across modern Vision--Language--Action (VLA) models (end-to-end policies that map camera images and a language instruction directly to robot motor commands), we evaluate 90 manipulation tasks across two independent MuJoCo~\cite{todorov2012mujoco} benchmarks and four public VLA checkpoints:
\begin{itemize}[leftmargin=1.5em,itemsep=2pt]
 \item \textbf{LIBERO (40 tasks, 7-DoF Franka arm, $n{=}800$ scenes):} two flow-matching policies ($\piof$~\cite{pi05} and $\pio$~\cite{pi0}) and one deterministic parallel-decoding policy ($\oft$~\cite{openvla_oft}).
 \item \textbf{Meta-World MT50 (50 tasks, 4-DoF Sawyer arm, $n{=}1{,}000$ scenes):} the 450M flow-matching policy $\text{SmolVLA}$~\cite{smolvla}.
\end{itemize}
Once oracle early termination is disabled, every model suffers post-success regression (Figure~\ref{fig:overview}a). On LIBERO when the execution time budget doubles beyond the benchmark default ($2H$), all three policies reach the goal in $94.4\%$--$97.4\%$ of scenes, yet lose $12.0\pp$--$15.1\pp$ native ($11.5\pp$--$14.9\pp$ after holding still) by episode end, including deterministic $\oft$ with zero sampling noise ($96$ native / $92$ post-hold undone rollouts). On Meta-World MT50, the effect is even sharper: SmolVLA loses $25.8\pp$ \emph{already within the standard $1H{=}500$-step budget} ($52.6\% \to 26.8\%$, and $28.7\pp$ at $2H$). Brief predicate crossings ($<10$ consecutive steps) account for only $1\%$--$6\%$ of regressions; typical undone rollouts hold the goal continuously for $41$--$172$ steps before excess arm motion destroys it.

\paragraph{Why autonomous stopping is asymmetric.}
Recent studies show that frozen VLA hidden states naturally encode monitoring signals such as failure risk~\cite{safe2025,vlatug2026}, value~\cite{zhang2026frozen}, and task progress~\cite{bhardwaj2026progress}. Turning those signals into a closed-loop stop trigger, however, faces a sharp asymmetry. Stopping too early causes irreversible failure: an object can momentarily satisfy a success check while still sliding or held in the gripper, so halting prematurely drops or destabilizes it with no recovery. Stopping too late exposes the robot to post-success drift while wasting inference compute. The central thesis of this report is therefore simple: \emph{a robot should predict whether stopping right now will preserve success, rather than whether the task currently appears successful.}

\paragraph{Overview of findings: a three-layer investigation.}
We structure this report around three progressive questions that unite inference-time risk-controlled stopping with training-time policy internalization:

\begin{enumerate}[leftmargin=1.5em,itemsep=4pt]
 \item \textbf{Can a frozen VLA know when to stop? Physical-hold supervision and LTT risk control (Sections~\ref{sec:method}--\ref{sec:controls}).}
 At each regular policy call, we tap hidden states already computed by the frozen VLA backbone (zero extra Transformer FLOPs; $<0.1\text{\,ms}$ on CPU) and supervise a lightweight stop head ($T_{\text{con}}$) directly on \emph{30-step physical freeze-and-hold outcomes}, calibrated via fixed-sequence Learn-then-Test (LTT, $\alpha{=}0.05$)~\cite{ltt}. In standard-$1H$ live rollouts, $T_{\text{con}}$ lifts Meta-World post-hold success by $+9.1\pp$ ($92$ rescues for $1$ harm, $-20.3\%$ wall-clock) under conservative $L_{\text{con}}$ and $+13.3\pp$ ($-32.2\%$ wall-clock; $+15.3\pp$ at $2H$) under $L_{\text{harm}}$, while frozen stop heads cut LIBERO $1H$ wall-clock time by $29.9\%$--$35.8\%$ ($+0.9\pp$ to $+3.5\pp$) and prevent $2H$--$3H$ degradation. Controlled ablations isolate consistent gains of physical hold labels over instantaneous predicates on dynamic Meta-World tasks ($+2.9\pp$--$+4.9\pp$ primary/confirm; $+1.1\pp$--$+1.2\pp$ at matched $5\%$ risk across 15 repeats), separate native VLA latents from task-ID/time shortcuts and cosine memory banks under matched calibration, and demonstrate branch-free 27B VLM distillation on LIBERO ($+5.5\pp$--$+6.5\pp$).

 \item \textbf{Can we teach a VLA to stop in its own weights? Teacher-action anchoring, distillation, and hysteresis LTT (Sections~\ref{sec:anchored_train} and~\ref{sec:training}).}
 Turning to policy-weight adaptation as a co-equal methodological pillar, we uncover a sharp label-timing asymmetry (shifting stop demonstrations $-20$ steps early costs $-26.8\pp$, whereas $+40$-step delay costs $-0.5\pp$) and introduce three core training techniques: (i) \emph{three-segment teacher-action anchoring} (\texttt{Ea40}), which eliminates pre-goal capability drift on flow-matching policies and raises $\pio$ retention along the progression $626 \to 653 \to 693/800$; (ii) \emph{oracle-free stop distillation} (\texttt{ETc} from $T_{\text{con}}$ and \texttt{E27} from a 27B VLM), removing simulator timestamps during policy training while transferring to 4-fold unseen tasks ($+4.4\pp$/$+6.5\pp$ on $\piof$); and (iii) \emph{hysteresis LTT} (\texttt{JT*}), which rescues jointly trained termination heads from $-7.4\pp$ to $+10.5\pp$. Together, anchored LoRA internalizes monitor-free, horizon-agnostic stopping on LIBERO ($+8.4\pp$--$+9.6\pp$ at $3H$).

 \item \textbf{How do frozen stopping and policy internalization compose? Two-way dual-line synergy (Section~\ref{sec:training}).}
 Rather than competing, inference-time stopping and policy-weight internalization reinforce each other in both directions. First, inference-side $T_{\text{con}}$ supplies oracle-free supervision to distill self-contained \texttt{ETc} checkpoints. Second, even after a VLA is fine-tuned to stop, mounting a base-trained frozen stop head \emph{zero-shot} onto its adapted hidden states requires no retraining, adds $+3.0\pp$--$+15.0\pp$ on long-horizon \texttt{libero\_10} tasks, cuts $18\%$--$56\%$ of rollout wall-clock time, and restores calibrated termination. We also map the boundary of lightweight monitoring: across $3{,}320$ live rollouts, stopping fixes post-success regression at $>10{:}1$ rescue-to-harm, whereas blind mid-episode resampling fails on pre-goal errors ($1{:}1$).
\end{enumerate}
\section{Post-Success Regression Across Benchmarks and VLAs}
\label{sec:problem}

Before designing a stopping rule, we need a clear vocabulary to distinguish a policy that \emph{never solved the task} from one that \emph{solved the task and later ruined it}. Table~\ref{tab:notation_guide} summarizes the key terms and symbols used throughout the report.

\begin{table}[t]
 \centering
 \small
 \setlength{\tabcolsep}{5pt}
 \begin{tabular}{llp{9.4cm}}
 \toprule
 \textbf{Symbol / Term} & \textbf{Plain Name} & \textbf{Meaning in This Report} \\
 \midrule
 $H$, $1H$/$2H$/$3H$ & Time budget (horizon) & Standard max control steps ($1H$) and $2\times$/$3\times$ extended budgets ($2H$, $3H$). \\
 $A_T$, $F_T$, $D_T$ & Attain / Retain / Regress & $A_T$: solved at any step $\le T$; $F_T$: still solved at step $T$; $D_T = A_T(1{-}F_T)$: solved then undone. \\
 $g_t$ vs.\ $h(t)$ & Instant vs.\ Hold success & $g_t$: simulator success right at step $t$; $h(t)$: still solved after a \emph{30-step freeze-and-hold}. \\
 $T_{\text{con}}$ & Hold-consequence head & Our stop head: predicts post-hold stability $h(t)$ from frozen VLA hidden states ($<0.1\text{\,ms}$ CPU). \\
 $T$, $T_{\text{inst}}$, $P_{\text{hold}}$ & Comparison stop heads & $T$: remaining steps to first success; $T_{\text{inst}}$: instantaneous $g_t$; $P_{\text{hold}}$: BCE classifier on $h(t)$. \\
 $L_{\text{con}}$ vs.\ $L_{\text{harm}}$ & Two stopping risk losses & $L_{\text{con}}$: penalizes \emph{any} failed stop; $L_{\text{harm}}$: penalizes stopping early only when continuing would succeed. \\
 LTT ($\alpha{=}0.05$) & Risk calibration & Learn-then-Test: selects thresholds with a $5\%$ risk bound (or abstains safely via \texttt{NO\_RULE}). \\
 Primary / Confirm & Held-out test splits & Disjoint initial-state test pools (LIBERO: \texttt{conf4}/\texttt{conf3}, $n{=}800$; Meta-World: \texttt{conf1}/\texttt{conf2}, $n{=}1{,}000$). \\
 \bottomrule
 \end{tabular}
 \caption{\textbf{Quick reference for key terms and symbols.} Every experiment in this report is built from these eight building blocks; exact code identifiers for reproducibility are mapped in Appendix~\ref{app:details}.}
 \label{tab:notation_guide}
\end{table}

\subsection{Separating Goal Attainment from Goal Retention}
\label{sec:metrics}

Consider a single episode (or \emph{rollout}) starting from initial scene $x_0$ with language instruction $\ell$, default benchmark horizon $H$, execution budget $T \in \{H, 2H, 3H\}$, and binary simulator success predicate $g_t \in \{0,1\}$. We summarize each rollout with three indicators:
\begin{equation}
 A_T = \max_{0 \le t \le T} g_t, \qquad F_T = g_T, \qquad D_T = A_T (1 - F_T).
 \label{eq:decomp}
\end{equation}
\textbf{Attainment ($A_T$)} measures whether the robot ever satisfied the goal up to step $T$ (matching standard oracle-terminated benchmarks), \textbf{retention ($F_T$)} measures whether the goal is still satisfied at step $T$, and \textbf{post-success regression ($D_T$)} counts rollouts that succeeded earlier ($A_T{=}1$) but ended in failure ($F_T{=}0$). Because $F_T = A_T - D_T$, any terminal gain decomposes cleanly into attainment changes minus regression changes, ruling out trivial tricks such as freezing at step $0$ (which eliminates regression only by destroying attainment).

\paragraph{Sustained regression vs.\ brief predicate flickering.}
Could $A_T = \max_t g_t$ simply be inflated by one-frame mid-air contacts? To check, we record $L_{\max}$ (the longest uninterrupted streak of consecutive steps with $g_t{=}1$) for every regressed episode. Across all four VLAs, brief crossings ($L_{\max} < 10$ steps) explain only \textbf{1\%--4\%} of LIBERO regressions ($\piof$: $4/101$; $\pio$: $4/121$; $\oft$: $1/96$) and \textbf{4.9\%--6.2\%} of Meta-World regressions ($16/258$ at $1H$; $14/287$ at $2H$). Typical undone episodes keep the goal satisfied continuously for a median of \textbf{127--172 steps} on LIBERO and \textbf{41--50 steps} on Meta-World before excess arm motion destroys the result. Even requiring at least 30 uninterrupted steps of success ($L_{\max} \ge 30$), post-success regression still affects $10.1\%$--$12.4\%$ of LIBERO $2H$ rollouts and $17.6\%$--$20.7\%$ of Meta-World rollouts.

\subsection{A Unified Physical Stopping Protocol: The 30-Step Freeze-and-Hold}
\label{sec:hold_protocol}

Stopping a physical robot does not freeze physics instantaneously: a freshly released object can still roll, tip over, or spring back out of its target zone. To evaluate stopping identically in offline replay audits and live closed-loop rollouts, we define a unified \emph{30-step freeze-and-hold} intervention. Whenever a stopping rule fires at a check step $t \in \mathcal{G} = \{\Delta, 2\Delta, \dots, T\}$, the controller executes 30 steps of zero end-effector displacement while holding the last commanded gripper action $u^{\text{grip}}_{t-1}$:
\begin{equation}
 a^{\text{hold}}_j = (\mathbf{0},\, u^{\text{grip}}_{t-1}), \qquad j = 1,\dots,30,
 \label{eq:hold_action}
\end{equation}
where $\mathbf{0} \in \R^6$ on 7-DoF LIBERO ($20\text{\,Hz}$ control, $1.5\text{\,s}$ for 30 steps) and $\mathbf{0} \in \R^3$ on 4-DoF Meta-World ($80\text{\,Hz}$ control, $0.375\text{\,s}$ for 30 steps; 60-step transfers of $3.0\text{\,s}$ and $0.75\text{\,s}$ are evaluated in Section~\ref{sec:exp_harm_dist} and Appendix Table~\ref{tab:braking_hold60}).

Let $h(t) \in \{0,1\}$ denote whether the goal still holds \emph{after} those 30 settling steps. A stopping rule that fires at step $\tau \le T$ receives terminal outcome $h(\tau)$; if it never fires, it receives $h(T)$ at the budget limit. The best achievable score on the check grid, $O_{\mathcal{G}} = \max\bigl(h(T), \max_{t \in \mathcal{G}} h(t)\bigr)$, defines the exact \emph{stopping headroom} $O_{\mathcal{G}} - h(T)$: the maximum gain recoverable purely by choosing when to stop, without modifying a single pre-stop action.

\subsection{Benchmarks, VLA Policies, and Measured Regression}
\label{sec:cross_vla_law}

Modern VLAs output an \emph{action chunk} (a short sequence of future control commands) on each forward call. We evaluate four public checkpoints spanning three VLM backbones, two robot arms, and two MuJoCo suites, checking for a stop every $\Delta$ steps (a multiple of each policy's native chunk size):
\begin{enumerate}[leftmargin=1.5em,itemsep=3pt]
 \item \textbf{LIBERO (40 tasks, 7-DoF Franka, \texttt{robosuite}~\cite{zhu2020robosuite}):} Default horizons across the four task suites are $H{=}220$ (\texttt{spatial}), $280$ (\texttt{object}), $300$ (\texttt{goal}), and $520$ (\texttt{libero\_10}). We test $\piof$ and $\pio$ (PaliGemma~\cite{beyer2024paligemma} flow-matching~\cite{lipman2023flow} policies, 5 steps/call, check stride $\Delta{=}20$) and $\oft$ (Llama-2 7B deterministic parallel-decoding policy, 8 steps/call, $\Delta{=}40$). We partition 90 distinct initial scenes per task into a training pool ($1{,}920$ scenes), a Primary test split (\texttt{conf4}, $n{=}800$), and an independent Confirmation split (\texttt{conf3}, $n{=}800$).
 \item \textbf{Meta-World MT50 (50 tasks, 4-DoF Sawyer, \texttt{metaworld}):} We test $\text{SmolVLA}$ (450M SmolVLM2 flow-matching policy, 50 steps/call, $\Delta{=}50$, $H{=}500$) across all 50 tasks spanning four difficulty tiers (28 easy, 11 medium, 6 hard, 5 very hard), with oracle early termination disabled. We use 32 seeds/task for the training pool ($1{,}600$ scenes) and two disjoint 20-seed/task evaluation splits: Primary (\texttt{conf1}) and Confirmation (\texttt{conf2}, $n{=}1{,}000$ each).
\end{enumerate}
Because $\Delta$ differs across architectures ($20$, $40$, or $50$ steps), mean stop times are compared strictly within each policy family. Importantly, LIBERO's default horizons ($H \in \{220, 280, 300, 520\}$) are tightly tuned per task suite and thus act as an implicit timer oracle that cuts episodes off shortly after typical completion before the policy has to halt on its own. In real deployment---or under a single shared timeout such as Meta-World's uniform $500$-step $1H$---completion time is unknown in advance and execution budgets must be conservative. Evaluating LIBERO at $2H$ and $3H$ therefore removes this suite-tuned timer cut-off and directly tests whether a policy can stop autonomously regardless of the allotted horizon.

\begin{table}[t]
 \centering
 \small
 \setlength{\tabcolsep}{3.6pt}
 \resizebox{\textwidth}{!}{%
 \begin{tabular}{llrrrrrrrrr}
 \toprule
 \textbf{Benchmark / VLA} & \textbf{Split ($n$)} & \textbf{Ever Attained ($A_T$)} & \textbf{Native End ($g_T$)} & \textbf{Hold End ($h(T)$)} & \textbf{Regress ($A_T{-}g_T$)} & \textbf{Brief ($<10$st)} & \textbf{Med.\ $L_{\max}$} & \textbf{Hold Oracle ($O_{\mathcal{G}}$)} & \textbf{Headroom} \\
 \midrule
 LIBERO $\piof$ ($2H$, Flow) & Primary (800) & 779 (97.4\%) & 678 (84.8\%) & 679 (84.9\%) & 101 ($-12.6\pp$) & 4 / 101 (4.0\%) & 127 st. & 774 (96.8\%) & $+95$ ($+11.9\pp$) \\
 LIBERO $\pio$ ($2H$, Flow) & Primary (800) & 755 (94.4\%) & 634 (79.3\%) & 636 (79.5\%) & 121 ($-15.1\pp$) & 4 / 121 (3.3\%) & 172 st. & 750 (93.8\%) & $+114$ ($+14.3\pp$) \\
 LIBERO $\oft$ ($2H$, Det.) & Primary (800) & 779 (97.4\%) & 683 (85.4\%) & 687 (85.9\%) & 96 ($-12.0\pp$) & 1 / 96 (1.0\%) & 168 st. & 770 (96.3\%) & $+83$ ($+10.4\pp$) \\
 \midrule
 Meta-World SmolVLA ($1H$) & Primary (1000) & 526 (52.6\%) & 268 (26.8\%) & 267 (26.7\%) & 258 ($-25.8\pp$) & 16 / 258 (6.2\%) & 41 st. & 465 (46.5\%) & $+198$ ($+19.8\pp$) \\
 Meta-World SmolVLA ($2H$) & Primary (1000) & 531 (53.1\%) & 244 (24.4\%) & 242 (24.2\%) & 287 ($-28.7\pp$) & 14 / 287 (4.9\%) & 50 st. & 470 (47.0\%) & $+228$ ($+22.8\pp$) \\
 Meta-World SmolVLA ($2H$) & Confirm (1000) & 523 (52.3\%) & 243 (24.3\%) & 242 (24.2\%) & 280 ($-28.0\pp$) & --- & --- & 457 (45.7\%) & $+215$ ($+21.5\pp$) \\
 \bottomrule
 \end{tabular}%
 }
 \caption{\textbf{Post-success regression across two benchmarks and four VLA policies, separating all three endpoints.} Columns distinguish \textbf{Ever Attained} ($A_T$), \textbf{Native End} ($g_T$ without a post-rollout hold), and \textbf{30-Step Hold End} ($h(T)$). Native regression $A_T - g_T$ is $12.0\pp$--$15.1\pp$ on LIBERO $2H$ (hold-endpoint regression $A_T - h(T)$: $11.5\pp$--$14.9\pp$) and $25.8\pp$ on Meta-World already at $1H$ ($28.7\pp$ at $2H$). Standard $1H$ live hold baselines on LIBERO are $729$ ($\piof$), $687$ ($\pio$), and $721$ ($\oft$). Headroom is $O_{\mathcal{G}} - h(T)$.}
 \label{tab:cross_vla_law}
\end{table}

\paragraph{Stopping headroom, persistent task semantics, and why base policies keep moving.}
Table~\ref{tab:cross_vla_law} shows substantial stopping headroom on every benchmark: $+10.4\pp$ to $+14.3\pp$ on LIBERO $2H$, and $+19.8\pp$ to $+22.8\pp$ on Meta-World MT50 (affecting every difficulty tier already at $1H$: easy $-28.0\pp$, medium $-27.3\pp$, hard $-14.2\pp$, very hard $-24.0\pp$). To verify that Meta-World regression is not merely an artifact of spring-back buttons or transient contact predicates, we decompose all 50 tasks by physical goal persistence (Appendix Table~\ref{tab:task_semantics}): excluding all 12 transient button, spring-handle, lever, and reach tasks ($-35.4\pp$ at $1H$) still leaves \textbf{$-22.8\pp$ $1H$ regression} ($+17.4\pp$ $1H$ / $+20.3\pp$ $2H$ hold headroom) across the 38 persistent-state tasks---led by 27 persistent object-placement, assembly, sliding, and pushing tasks ($-26.9\pp$, e.g.\ \texttt{disassemble} $18{\to}0$, \texttt{plate-slide-side} $20{\to}0$, \texttt{push-wall} $15{\to}1$) and 11 articulated-mechanism tasks ($-12.7\pp$, e.g.\ \texttt{door-open} $18{\to}0$). Even restricting strictly to the 25 tasks with zero non-persistent attainment gap ($O_{\mathcal{G},1H}{=}A_{1H}$) retains $-17.8\pp$ regression ($+18.0\pp$ headroom), and all 40 LIBERO tasks have persistent goals.

Inspecting matched 50-step windows right after completion ($[c, c{+}50]$) confirms the physical cause. Because demonstrations terminate upon completion, base policies never learn to hold still afterward and keep issuing arm motion: average end-effector speed is $1.26\times$--$1.38\times$ higher on regressed vs.\ retained LIBERO rollouts ($0.00163$ vs.\ $0.00121\text{\,m/step}$ on $\piof$; $0.00162$ vs.\ $0.00117$ on $\pio$; $0.00091$ vs.\ $0.00072$ on $\oft$) and $1.14\times$ higher on Meta-World ($0.00294$ vs.\ $0.00257\text{\,m/step}$). Live-vs-offline simulator equivalence is audited in Appendix~\ref{app:audit}.
\section{Risk-Controlled Internal Stopping}
\label{sec:method}

\begin{figure}[t]
 \centering
 \includegraphics[width=\textwidth]{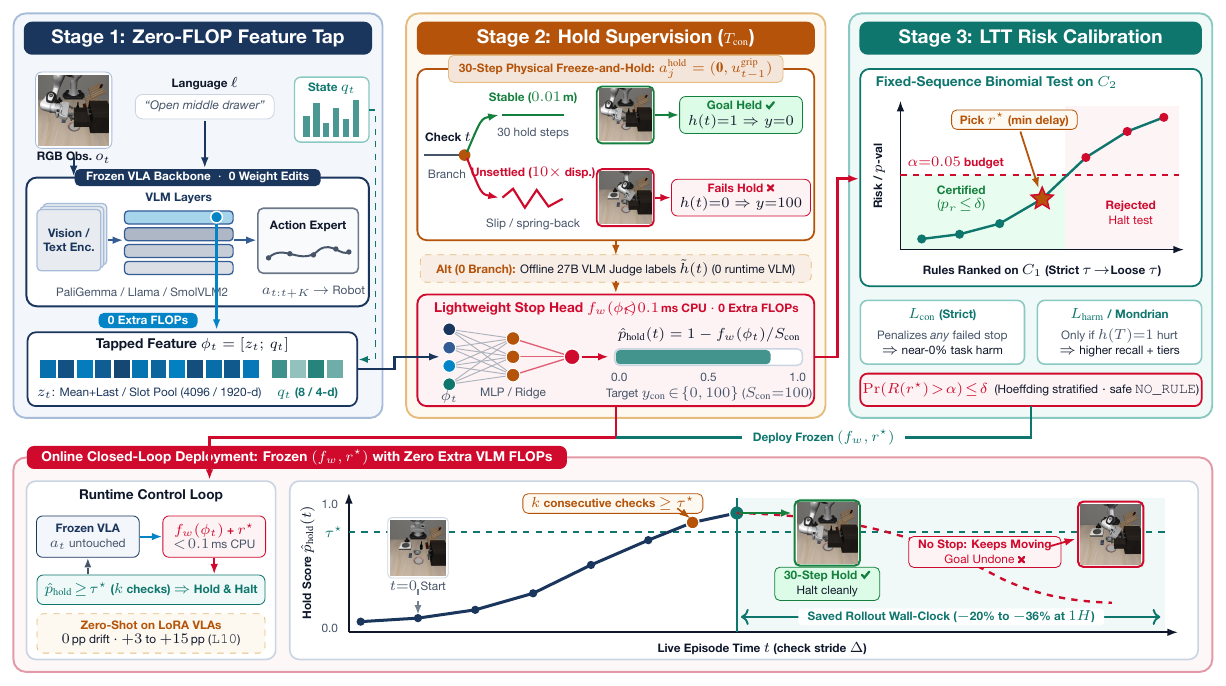}
 \caption{\textbf{Algorithmic framework for risk-controlled internal stopping.} \textbf{Stage 1} taps internal hidden states already computed during the frozen VLA forward pass (zero extra Transformer FLOPs) and concatenates robot proprioception $q_t$. \textbf{Stage 2} supervises a lightweight MLP/Ridge stop head $f_w(\phi_t)$ ($<0.1\text{\,ms}$ CPU) directly on 30-step physical freeze-and-hold outcomes $h(t)$ (or optional zero-branching offline 27B VLM labels $\tilde{h}(t)$). \textbf{Stage 3} calibrates stopping rules $r{=}(\theta, k, g)$ via fixed-sequence binomial LTT ($\alpha{=}0.05$, valid under task-stratified sampling by Hoeffding's theorem) under $L_{\text{con}}$, $L_{\text{harm}}$, or Mondrian groups. At deployment (\textbf{bottom}), the frozen pair $(f_w, r^\star)$ halts execution cleanly without modifying pre-stop actions and also composes zero-shot with LoRA stop-tuned VLAs.}
 \label{fig:framework}
\end{figure}

Figure~\ref{fig:framework} illustrates our three-stage framework. The pretrained VLA stays completely frozen. Whenever the policy runs to generate its next action chunk, a lightweight stop head reads internal hidden states already computed during that forward pass, estimates whether halting immediately leaves the task solved after a 30-step physical hold, and triggers a freeze-and-hold once its confidence clears a statistically calibrated threshold.

\subsection{Stage 1: Zero-Extra-FLOP Internal Feature Taps}
\label{sec:internal_feat}

Every VLA forward pass already encodes the camera images and language instruction inside a large vision--language backbone before outputting motor actions. Rather than running a second vision encoder or an external VLM judge, we tap those existing hidden states (\textbf{zero extra Transformer FLOPs}) and concatenate the robot's \emph{proprioception} $q_t$ (end-effector pose and gripper state) into a single vector $\phi_t = [z_t;\, q_t]$:
\begin{itemize}[leftmargin=1.5em,itemsep=3pt]
 \item \textbf{$\piof$ and $\pio$ (check every $\Delta{=}20$ steps, $\phi_t \in \R^{4104}$):} Average-pool and take the final token of the PaliGemma prefix hidden states $H^{\text{pre}}_t \in \R^{L \times 2048}$ to form $z_t \in \R^{4096}$, concatenated with 8-D proprioception $q_t \in \R^8$.
 \item \textbf{$\oft$ (check every $\Delta{=}40$ steps, $\phi_t \in \R^{4104}$):} Average-pool the 56 action slots natively returned by \texttt{predict\_action} (\texttt{actions\_hidden\_states} $\in \R^{56 \times 4096}$) to form $z_t \in \R^{4096}$, concatenated with $q_t \in \R^8$.
 \item \textbf{SmolVLA (check every $\Delta{=}50$ steps, $\phi_t \in \R^{1924}$):} Take masked-mean and last-valid pooling of the SmolVLM2 prefix hidden states $H^{\text{pre}}_t \in \R^{L \times 960}$ to form $z_t \in \R^{1920}$, concatenated with 4-D end-effector state $q_t \in \R^4$.
\end{itemize}
Evaluating $\phi_t$ with a tiny 2-layer MLP or linear Ridge head takes \textbf{$<0.1\text{\,ms}$ on CPU} and adds zero extra backbone inference latency.

\subsection{Stage 2: Hold-Consequence Supervision ($T_{\text{con}}$)}
\label{sec:supervision}

There are three natural ways to label a training checkpoint at step $t$:
\begin{enumerate}[leftmargin=1.5em,itemsep=2pt]
 \item \textbf{Remaining time to first success ($T$):} Predict a clipped countdown $y_T(t) = \mathrm{clip}(c - t,\, 0,\, \mathrm{CAP}_T)$ to the first verified success step $c$ (with $0$ for all $t \ge c$, and $\mathrm{CAP}_T$ on rollouts that never succeed; $\mathrm{CAP}_T{=}100$ on LIBERO and $\mathrm{CAP}_T{=}200$ on Meta-World).
 \item \textbf{Instantaneous success ($T_{\text{inst}}$):} Predict whether the simulator success predicate is true \emph{right now} ($g_t \in \{0,1\}$).
 \item \textbf{Physical hold consequence ($T_{\text{con}}$, ours):} Predict directly whether the goal will \emph{still hold} after executing a 30-step freeze-and-hold (Eq.~\ref{eq:hold_action}) starting at step $t$:
 \begin{equation}
  y_{\text{con}}(t) = S_{\text{con}} \cdot \bigl(1 - h(t)\bigr) \in \{0,\, S_{\text{con}}\},
  \label{eq:target_Tcon}
 \end{equation}
 where the target scale is fixed at $S_{\text{con}}{=}100$ on both LIBERO and Meta-World (distinct from Meta-World's remaining-time cap $\mathrm{CAP}_T{=}200$). Lower predicted scores mean higher confidence that stopping now will stay solved; higher scores mean keep moving.
\end{enumerate}

The difference matters whenever objects bounce, slide, or stay suspended in the gripper (common in Meta-World): both $T$ and $T_{\text{inst}}$ label the first instant $g_t$ flashes true as ``done,'' even when halting right then loses the task during the 30-step hold. $T_{\text{con}}$ trains directly on the physical consequence of halting.

\paragraph{Data splits and additional supervision controls.}
For every VLA, we split its training pool ($1{,}920$ LIBERO or $1{,}600$ Meta-World rollouts) by task into four disjoint subsets: fitting ($H_{\text{train}}$), model selection ($H_{\text{val}}$), LTT calibration ($C = C_1 \cup C_2$), and risk audit ($H_{\text{test}}$). We fit both a 2-layer ReLU MLP and $\ell_2$-regularized Ridge regression on standardized $\phi_t$, picking the architecture with lower $H_{\text{val}}$ error strictly before calibration. To isolate what drives $T_{\text{con}}$'s gains, Section~\ref{sec:results} also tests \textbf{sustained remaining time ($T_{\text{sust}}$)} (replacing first success $c$ with first hold-stable step $c_{\text{hold}}$), \textbf{calibrated BCE classification ($P_{\text{hold}}$)} on the exact same $h(t)$ label (isolating the $h(t)$ label from MSE vs.\ BCE loss), and \textbf{training-free feature matching (\texttt{feat-LTT})} via cosine similarity to stored completed states. Because exact $h(t)$ labels require offline 30-step simulator branches, Section~\ref{sec:controls} further evaluates \textbf{zero-branching 27B VLM distillation} (using only offline VLM answers), noisy-label sweeps, and branch-free terminal-window labels.

\subsection{Stage 3: Risk Control via Learn-then-Test (LTT)}
\label{sec:ltt}

A candidate stopping rule $r = (\theta, k, g)$ halts the robot at the first check step where the stop head stays at or below threshold $\theta$ for $k \in \{1, 2, 3, 4\}$ consecutive checks (optionally requiring an open-gripper command $g$). Equivalently, for $T_{\text{con}}$ we define normalized hold confidence $\hat{p}_{\text{hold}}(t) = 1 - f_w(\phi_t)/S_{\text{con}}$ ($S_{\text{con}}{=}100$ on both benchmarks), so requiring $\hat{p}_{\text{hold}}(t) \ge \tau$ is identical to raw score $f_w(\phi_t) \le \theta = (1-\tau)\,S_{\text{con}}$ (for example, $\tau{=}0.9$ on Meta-World triggers at $f_w(\phi_t) \le 10$, not $\le 20$).

\paragraph{Two complementary definitions of stopping risk.}
We want the earliest stopping rule whose premature-stop risk stays below $\alpha{=}0.05$ ($5\%$). For each episode $i$, we evaluate two risk definitions:
\begin{align}
 L_{\text{con}}(i; r) &= \ind{\tau_r(i) < \infty \,\wedge\, h_i(\tau_r(i)) = 0}, \label{eq:ltt_con} \\
 L_{\text{harm}}(i; r) &= \ind{\tau_r(i) < \infty \,\wedge\, h_i(\tau_r(i)) = 0 \,\wedge\, h_i(T) = 1}. \label{eq:ltt_harm}
\end{align}
In plain terms, \textbf{conservative failure risk ($L_{\text{con}}$)} targets \emph{conservative task-completion stops} for downstream handoffs by counting \emph{any} stop that ends in failure as an error, even if the rollout would never have succeeded anyway. Bounding the marginal all-episode risk $\Pr(\text{stop} \wedge \text{fail}) \le \alpha$ yields $2.08\%$--$5.36\%$ conditional stopped failure on LIBERO ($7.96\%$ on Meta-World) alongside $0.68\%$--$1.01\%$ conditional counterfactual harm on LIBERO ($0.29\%$ on Meta-World). \textbf{Counterfactual-harm risk ($L_{\text{harm}}$)} counts an error \emph{only when stopping early actively ruins a rollout that would have succeeded at $T$} ($h_i(T){=}1$), permitting higher recall and compute-saving \emph{failure aborts} alongside successful stops (two operationally distinct stop events for an upstream planner, separable via $\hat{p}_{\text{hold}}(\phi_t)$). Because LTT bounds marginal risk with all episodes $n$ in the denominator rather than $\Pr(\text{fail} \mid \text{stop})$, our audit tables report all four quantities side by side: stop coverage, marginal all-episode stopped failure ($L_{\text{con}}$), conditional stopped failure ($L_{\text{con}}/\text{coverage}$; e.g.\ $24.4\%$ on Meta-World $2H$ $L_{\text{harm}}$ vs.\ $7.96\%$ under $L_{\text{con}}$), and counterfactual harm ($L_{\text{harm}}$).

\paragraph{How fixed-sequence LTT chooses the threshold.}
Following Learn-then-Test~\cite{ltt,vovk2005conformal}, we split the calibration set into two halves, $C_1$ and $C_2$:
\begin{enumerate}[leftmargin=1.5em,itemsep=2pt]
 \item \textbf{Rank on $C_1$:} Keep rules that fire on at least a minimum share of episodes and sort them from lowest empirical risk to highest (breaking ties by fastest median stop time).
 \item \textbf{Test sequentially on $C_2$:} Walk down that fixed ranking and test each rule against the null hypothesis $R(r) > \alpha$ using an exact one-sided binomial test ($\alpha{=}0.05$; pre-specified confidence level $\delta{=}0.05$ for Meta-World $L_{\text{con}}$ where $n{=}300$, and $\delta{=}0.10$ elsewhere where $n{=}200$ or subgroup $n{\le}132$; remaining-time $T$ uses completion-time loss $L_T$ unless explicitly calibrated under $L_{\text{harm}}$). Stop at the first rule that fails ($p_r > \delta$).
 \item \textbf{Freeze or safely abstain:} Among all certified rules, freeze the fastest one on $C_1 \cup C_2$. If no rule passes, LTT safely abstains (\texttt{NO\_RULE}) and lets the policy run normally.
\end{enumerate}
Because calibration draws a fixed quota of episodes per task (heterogeneous task difficulties rather than i.i.d.\ draws), total calibration errors follow a Poisson-binomial distribution; by Hoeffding's theorem~\cite{hoeffding1956}, the exact one-sided binomial test remains valid and conservative, guaranteeing $\Pr(R(r^\star) > \alpha) \le \delta$ over the equal-weight task mixture (full proof in Appendix~\ref{app:ltt_proof}). In non-exchangeable settings (unseen tasks, LoRA composition, or transferring a $2H$-calibrated $L_{\text{harm}}$ rule to $1H$), we verify harm directly in live rollouts.

\subsection{Training-Time Policy Internalization: Teacher-Action Anchoring, Distillation, and Hysteresis LTT}
\label{sec:anchored_train}

As a co-equal second pillar complementing frozen-backbone stopping, we design training-time methods that internalize stopping directly into a VLA's own policy weights on the identical 1,920-rollout LIBERO pools, enabling single-checkpoint deployments without an external runtime monitor. Using LoRA~\cite{lora} ($r{=}32$, 2,000 updates, batch size 32, peak LR $5\times 10^{-5}$), we contrast naive stop fine-tuning baselines against three structured designs (code identifiers in parentheses):
\begin{itemize}[leftmargin=1.5em,itemsep=2pt]
 \item \textbf{Naive SFT baselines (\texttt{A}, \texttt{E}, \texttt{E40}):} \emph{Prefix-only} (\texttt{A}) fine-tunes on successful trajectories truncated at $c$ with no stop segment (isolating imitation drift). \emph{Unanchored immediate / delayed-40} (\texttt{E} / \texttt{E40}) append a 30-step stationary hold starting at $c$ or $c{+}40$ directly onto raw rollout data without protecting pre-goal actions.
 \item \textbf{Three-segment Teacher-Action Anchoring (\texttt{Ea40}, ours):} Sets hold onset at $t = c{+}40$ when the rollout remains successful at $c{+}40$ (falling back to $t = c$ otherwise) and constructs three distinct supervision segments: $[0, c)$ supervised with frozen base-policy action chunks (\emph{teacher-action anchoring}) to eliminate pre-goal capability drift; $[c, t)$ (when $t > c$) supervised with executed rollout actions; and $[t, t{+}30)$ appending the 30-step release-and-hold replay.
 \item \textbf{Oracle-free distilled stop training (\texttt{ETc} / \texttt{E27}, ours):} Replaces simulator completion timestamps $c$ with stop triggers distilled from a frozen 5-fold $T_{\text{con}}$ head (\texttt{ETc}, connecting inference-side stopping directly to policy training) or an offline Qwen-27B LTT judge (\texttt{E27}).
 \item \textbf{Joint termination head (\texttt{pi0Ea40d}) + hysteresis LTT (\texttt{JT*}, ours):} Adds an 8th termination output directly inside the $\pio$ LoRA policy trained on identical \texttt{Ea40} frames (following RT-1~\cite{rt1}), evaluated both under its naive $>0.5$ threshold and under our post-hoc consecutive-check LTT rule (\texttt{JT*}, $\lambda{=}0.95, k{=}2$).
\end{itemize}

\paragraph{Dual-line zero-shot composition.}
Because our frozen stop heads read the exact same internal hidden-state interface, any base-trained frozen stop head can also mount \textbf{zero-shot} onto LoRA stop-tuned checkpoints without retraining, combining internalized motion stabilization with finite-sample LTT risk guarantees.
\section{Inference-Time Stopping Across Four VLAs and Horizons ($1H$--$3H$)}
\label{sec:results}

Every experiment compares methods on paired initial scenes and matched random seeds. We report paired percentage-point differences (pp) and test significance at the 95\% confidence level via task-level cluster bootstrap~\cite{efron1994bootstrap} ($2{,}000$--$4{,}000$ resamples). All stop heads, LTT rules, and LoRA checkpoints are frozen strictly on training pools before evaluating held-out splits (LIBERO Primary/Confirm, $n{=}800$ each; Meta-World Primary/Confirm, $n{=}1{,}000$ each). Confirmation splits are disjoint initial-state pools drawn from the same scene samplers rather than cross-domain benchmarks.

\subsection{Live Closed-Loop Gains at Standard $1H$ and Extended $2H$/$3H$}
\label{sec:exp_live}

\begin{figure}[t]
 \centering
 \includegraphics[width=\textwidth]{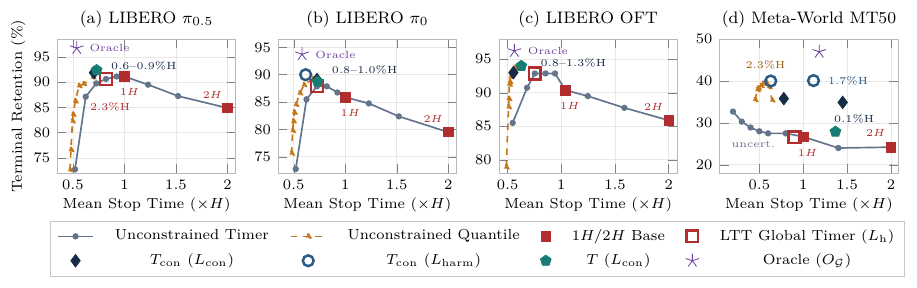}
 \caption{\textbf{Retention vs.\ mean stop time across four VLAs and two benchmarks.} Solid and dashed curves sweep unconstrained fixed timers ($0.3H$--$2.0H$) and per-task quantile timers without risk control; early fixed timers fail LTT due to premature-stop harm. Hollow crimson squares mark the LTT-certified global timer ($L_{\text{harm}}$); text tags give empirical paired harm (\%H). On LIBERO, $T_{\text{con}}$ outperforms all certified timers while cutting $1H$ wall-clock time by $30\%$--$36\%$ without needing to know $H$. On Meta-World MT50, $T_{\text{con}}$ beats the certified global timer ($26.6\%$) by $+8.3\pp$ ($L_{\text{con}}$, $0.1\%$ harm) and $+13.5\pp$ ($L_{\text{harm}}$, $1.7\%$ harm), and halves worst-task harm vs.\ the $q{=}0.80$ task-quantile timer ($15\%$ vs.\ $30\%$).}
 \label{fig:pareto}
\end{figure}

\begin{figure}[t]
 \centering
 \includegraphics[width=\textwidth]{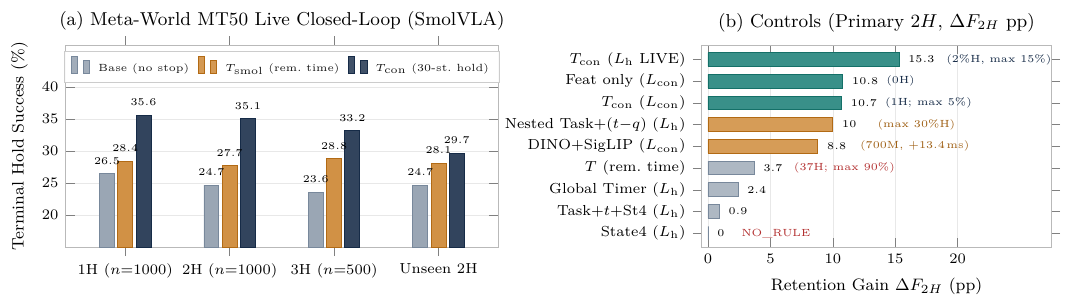}
 \caption{\textbf{Cross-benchmark validation on Meta-World MT50 (50 Sawyer tasks, SmolVLA 450M).} \textbf{(a)} Live closed-loop post-hold success across $1H$, $2H$, $3H$, and 5-fold unseen tasks. \textbf{(b)} Representation and shortcut controls at Primary $2H$: \texttt{State4} fails LTT, plain \texttt{Task+$t$+St4} reaches $+0.9\pp$, global timers reach $+2.4\pp$, and the stronger nested \texttt{Task+$(t{-}q)$} shortcut reaches $+10.0\pp$ (max $30\%$ harm), whereas pure SmolVLM2 latents alone (\texttt{Feat only}) reach $+10.8\pp$ ($0$ harms), beating 700M DINOv2+SigLIP ($+8.8\pp$), and live $T_{\text{con}}$ ($L_{\text{harm}}$) reaches $+15.3\pp$ ($2\%$ harm, max $15\%$).}
 \label{fig:metaworld}
\end{figure}

\begin{figure}[t]
 \centering
 \includegraphics[width=\textwidth]{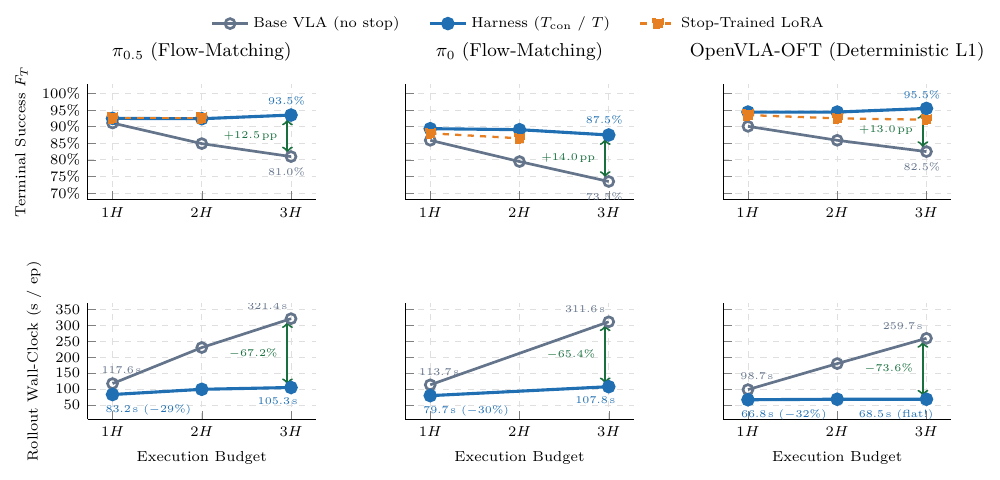}
 \caption{\textbf{Horizon-invariant retention and end-to-end rollout wall-clock time across $1H \to 2H \to 3H$ on LIBERO.} Unmodified VLAs degrade as budgets lengthen, while internal stopping keeps terminal retention flat and cuts $3H$ wall-clock time by $65.4\%$--$75.1\%$ ($3H$ live subsets use $n{=}200$ with $T_{\text{con}}$ on $\pio$/$\oft$ and $T_{\piof}$ on $\piof$).}
 \label{fig:horizon_law}
\end{figure}

Our primary benchmark evaluates frozen $T_{\text{con}}$ in paired live closed-loop rollouts at each suite's standard $1H$ horizon. Table~\ref{tab:live_main} collects the live closed-loop results across standard $1H$, extended $2H$--$3H$, and unseen tasks, while Figures~\ref{fig:pareto}, \ref{fig:metaworld}, and~\ref{fig:horizon_law} visualize the accuracy--speed trade-off and horizon invariance (complete offline $2H$ and confirmation tables appear in Appendix~\ref{app:audits}).

\begin{table}[t]
 \centering
 \small
 \setlength{\tabcolsep}{4.0pt}
 \resizebox{\textwidth}{!}{%
 \begin{tabular}{llrrrrr}
 \toprule
 \textbf{Benchmark / VLA} & \textbf{Live Closed-Loop Setting (Paired Interleaved)} & \textbf{Pairs ($n$)} & \textbf{Base Hold} & \textbf{Stop Head Hold} & \textbf{Gain ($\Delta$)} & \textbf{Wall-Clock Saved} \\
 \midrule
 \multirow{5}{*}{LIBERO $\piof$}
 & \textbf{Standard $1H$ (Primary, $T_{\text{con}}$)} & 800 & 729 (91.1\%) & \textbf{736 (92.0\%)} & $\mathbf{+0.88\pp}$ & \textbf{$-31.7\%$} \\
 & Standard $1H$ (Primary / Confirm, $T_{\piof}$) & 800 / 800 & 729 / 723 & 740 / 737 & $+1.38$ / $+1.75\pp$ & $-29.2$ / $-29.3\%$ \\
 & Extended $2H$ (Primary offline, $T_{\text{con}}$) & 800 & 679 (84.9\%) & 732 (91.5\%) & $+6.63\pp$ & $0.72H$ stop \\
 & $3H$ Stress Test (Primary, $T_{\piof}$) & 200 & 162 (81.0\%) & 187 (93.5\%) & $+12.50\pp$ & $-67.2\%$ \\
 & 4-Fold Unseen Tasks $2H$ (Primary, $T_{\text{ho}}$) & 400 & 335 (83.8\%) & 357 (89.3\%) & $+5.50\pp$ & $-39.8\%$ \\
 \midrule
 \multirow{5}{*}{LIBERO $\pio$}
 & \textbf{Standard $1H$ (Primary, $T_{\text{con}}$)} & 800 & 687 (85.9\%) & \textbf{715 (89.4\%)} & $\mathbf{+3.50\pp}$ & \textbf{$-29.9\%$} \\
 & Standard $1H$ (Confirm, $T_{\text{con}}$) & 800 & 688 (86.0\%) & 716 (89.5\%) & $+3.50\pp$ & $-30.6\%$ \\
 & Standard $1H$ (Primary, training-free \texttt{feat-LTT}) & 800 & 687 (85.9\%) & 704 (88.0\%) & $+2.13\pp$ & $-17.2\%$ \\
 & $3H$ Stress Test (Primary, $T_{\text{con}}$) & 200 & 147 (73.5\%) & 175 (87.5\%) & $+14.00\pp$ & $-65.4\%$ \\
 & 4-Fold Unseen Tasks $2H$ (Primary, $T_{\text{ho}}$) & 400 & 314 (78.5\%) & 341 (85.3\%) & $+6.75\pp$ & $-43.8\%$ \\
 \midrule
 \multirow{5}{*}{LIBERO $\oft$}
 & \textbf{Standard $1H$ (Primary, $T_{\text{con}}$)} & 800 & 721 (90.1\%) & \textbf{749 (93.6\%)} & $\mathbf{+3.50\pp}$ & \textbf{$-35.8\%$} \\
 & Standard $1H$ (Confirm, $T_{\text{con}}$) & 800 & 726 (90.8\%) & 752 (94.0\%) & $+3.25\pp$ (n.s.) & $-33.1\%$ \\
 & Extended $2H$ (Confirm, $T_{\text{con}}$) & 400 & 350 (87.5\%) & 382 (95.5\%) & $+8.00\pp$ & $-61.4\%$ \\
 & $3H$ Stress Test (Primary, $T_{\text{con}}$ / $T_{\oft}$) & 200 & 165 (82.5\%) & 188 / 191 & $+11.50$ / $+13.00\pp$ & $-75.1$ / $-73.6\%$ \\
 & 4-Fold Unseen Tasks $2H$ (Primary, $T_{\text{ho}}$) & 400 & 333 (83.3\%) & 357 (89.3\%) & $+6.00\pp$ & $-34.4\%$ \\
 \midrule
 \multirow{6}{*}{\shortstack[l]{Meta-World MT50\\SmolVLA}}
 & \textbf{Standard $1H$ (Primary, $T_{\text{con}}$ $L_{\text{con}}$)} & 1000 & 265 (26.5\%) & \textbf{356 (35.6\%)} & $\mathbf{+9.10\pp}$ & \textbf{$-20.3\%$} \\
 & \textbf{Standard $1H$ (Primary, $T_{\text{con}}$ $L_{\text{harm}}$)} & 1000 & 265 (26.5\%) & \textbf{398 (39.8\%)} & $\mathbf{+13.30\pp}$ & \textbf{$-32.2\%$} \\
 & Extended $2H$ (Primary / Confirm, $T_{\text{con}}$ $L_{\text{con}}$) & 1000 / 1000 & 247 / 238 & 351 / 346 & $+10.40$ / $+10.80\pp$ & $-26.4$ / $-25.9\%$ \\
 & \textbf{Extended $2H$ (Primary, $T_{\text{con}}$ $L_{\text{harm}}$)} & 1000 & 247 (24.7\%) & \textbf{400 (40.0\%)} & $\mathbf{+15.30\pp}$ & \textbf{$-41.4\%$} \\
 & $3H$ Stress Test (Primary, $T_{\text{con}}$ $L_{\text{con}}$) & 500 & 118 (23.6\%) & 166 (33.2\%) & $+9.60\pp$ & $-27.5\%$ \\
 & 5-Fold Unseen Tasks $2H$ (Primary, $T_{\text{con,ho}}$) & 1000 & 247 (24.7\%) & 297 (29.7\%) & $+5.00\pp$ & $-17.6\%$ \\
 \bottomrule
 \end{tabular}%
 }
 \caption{\textbf{Live closed-loop stopping results across all four VLAs and horizons ($1H$--$3H$, 30-step hold, $\alpha{=}0.05$).} Except for the single labeled $\piof$ offline $2H$ reference row, every row evaluates paired live closed-loop rollouts with zero extra Transformer FLOPs ($<0.1\text{\,ms}$ on CPU). All stop rules are calibrated once on the $2H$ pool and transferred without recalibration to $1H$ and $3H$ (validated empirically beyond the exchangeable $2H$ guarantee). Wall-clock time measures the entire episode from reset through rendering, physics, inference, and terminal hold; minor $0.2$--$0.5\pp$ Meta-World base offsets vs.\ Table~\ref{tab:cross_vla_law} reflect reset stochasticity on $2/50$ Sawyer tasks (Appendix~\ref{app:audit}). Complete offline $2H$ comparisons (including $T$, $P_{\text{hold}}$, and $T_{\text{sust}}$) are archived in Appendix Table~\ref{tab:offline_full}.}
 \label{tab:live_main}
\end{table}

In the live evaluations, standard-$1H$ execution already benefits on every VLA. On LIBERO, live $T_{\text{con}}$ cuts end-to-end rollout wall-clock time by $29.9\%$--$35.8\%$ while lifting primary-split retention on all three models: $\piof$ $+0.88\pp$ ($729 \to 736$, $10$ rescues for $3$ harms; $\piof$'s confirmation $1H$ and $3H$ live tests evaluate remaining-time $T_{\piof}$), $\pio$ $+3.50\pp$ (confirmed at $+3.50\pp$), and $\oft$ $+3.50\pp$ (confirm: $+3.25\pp$, n.s.). Relative to an oracle that halts at the first hold-stable check, $T_{\text{con}}$ stops within $1.03\times$--$1.34\times$ oracle steps.

On Meta-World MT50, live $T_{\text{con}}$ lifts standard-$1H$ post-hold success from $26.5\%$ to $35.6\%$ ($+9.10\pp$, $92$ rescues vs.\ $1$ harm, $-20.3\%$ wall-clock) under conservative $L_{\text{con}}$, and to $39.8\%$ ($+13.30\pp$, $154$ rescues vs.\ $21$ harms, $-32.2\%$ wall-clock) under $L_{\text{harm}}$. At $2H$, live $T_{\text{con}}$ reaches $+15.30\pp$ ($247 \to 400$, $-41.4\%$ wall-clock, $2.0\%$ harm), while confirmation $L_{\text{con}}$ achieves $+10.80\pp$ with $0$ harms. Stopping occurs at $0.97\times$ ($L_{\text{harm}}$) to $1.20\times$ ($L_{\text{con}}$) oracle steps, with positive gains spread across $25/50$ tasks ($22/50$ positive and $0/50$ negative under $L_{\text{con}}$).

When execution budgets double or triple ($1H \to 2H \to 3H$), unmodified LIBERO policies lose accuracy steeply, whereas frozen internal stop heads keep retention flat and cut $3H$ wall-clock time by $65.4\%$--$75.1\%$ (Figure~\ref{fig:horizon_law}). Across $15$ repeated trials per VLA ($5$ random calibration splits $\times$ $3$ head seeds), $L_{\text{harm}}$ LTT certifies in $60/60$ ($100\%$) runs with low variance: LIBERO $\piof$ $+7.03 \pm 0.60\pp$, $\pio$ $+9.50 \pm 0.54\pp$, $\oft$ $+6.98 \pm 0.57\pp$, and Meta-World $+15.25 \pm 1.08\pp$. Held-out $L_{\text{con}}$ test risks align with $\alpha{=}5\%$ across all four models ($1.9\%$ $\piof$, $4.6\%$ $\pio$, $5.3\%$ $\oft$---within one binomial SE of $5\%$ at $n{=}800$---and $2.7\%$ Meta-World).

\subsection{Why 30-Step Physical Hold Supervision ($T_{\text{con}}$) Matters}
\label{sec:exp_tcon_vs_t}

Does supervising directly on 30-step physical hold outcomes $h(t)$ truly outperform simpler targets? On quasi-static LIBERO tasks, objects settle quickly after first success, so all four supervision objectives ($T_{\text{con}}$, remaining-time $T$, sustained-completion $T_{\text{sust}}$, and calibrated BCE $P_{\text{hold}}$) perform similarly (frozen $T_{\text{con}} - T$ is $+1.12\pp$ on $\pio$ and within $\pm 0.9\pp$ on $\piof$/$\oft$; Appendix Table~\ref{tab:offline_full}). On dynamic Meta-World tasks, however, the supervision target drives large differences (Table~\ref{tab:gt_vs_ht}).

\paragraph{Beating remaining-time ($T$), sustained ($T_{\text{sust}}$), and BCE ($P_{\text{hold}}$) on Meta-World.}
Under matched $L_{\text{harm}}$ and Mondrian LTT calibration on Meta-World, remaining-time $T$ reaches only $+5.10\pp$ (worst-task harm $80\%$) and $+3.20\pp$ (Mondrian, worst-task $40\%$), trailing $T_{\text{con}}$ by $+10.8\pp$ and $+12.7\pp$ paired (live $T_{\text{con}}$ also beats live $T$ by $+7.2\pp$ at $1H$ and $+7.4\pp$ at $2H$). Replacing noisy first-success $c$ with the first hold-stable step ($T_{\text{sust}}$) improves $L_{\text{harm}}$ to $+10.40\pp$, yet $T_{\text{sust}}$ still fails strict $L_{\text{con}}$ (\texttt{NO\_RULE}) and lags $T_{\text{con}}$ by $5.5\pp$. By contrast, a calibrated BCE classifier $P_{\text{hold}}$ trained on the \emph{exact same} $h(t)$ label achieves $+14.90\pp$ ($L_{\text{harm}}$) and $+14.20\pp$ (Mondrian), close to $T_{\text{con}}$ while incurring $2\times$ higher worst-task harm ($30\%$ vs.\ $15\%$). This confirms that the decisive gain comes from the physical hold label $h(t)$ rather than MSE vs.\ BCE loss.

\paragraph{Isolating physical hold $h(t)$ vs.\ instantaneous ``done now?'' $g_t$ ($T_{\text{inst}}$) and matched-risk Pareto frontiers.}
To measure directly what 30-step physical branching buys over a binary ``is the goal satisfied right now?'' detector, we hold features, head architectures, data splits, and LTT budgets ($\alpha{=}0.05$) fixed and swap \emph{only} the training label from $h(t)$ to $g_t$ (Table~\ref{tab:gt_vs_ht}, Part~B). On Meta-World under strict conservative calibration ($L_{\text{con}}$), $T_{\text{con}}$ beats $T_{\text{inst}}$ significantly (paired task-cluster bootstrap $p{<}0.05$) across every split, horizon, and loss family: $+3.10\pp^\ast$ on Primary $2H$ (cutting worst-task harm from $10\%$ to $5\%$), $+2.90\pp^\ast$ at $1H$ ($10\%$ to $5\%$), $+4.90\pp^\ast$ on Confirm $2H$ ($5\%$ vs.\ $5\%$), and $+4.60\pp^\ast$ under BCE ($P_{\text{hold}}$ vs.\ $P_{\text{inst}}$), while maintaining $+2.10\pp^\ast$--$+2.70\pp^\ast$ gains under tighter end-to-end $g$-$L_{\text{con}}$ calibration where realized risk is closely matched ($2.1\%$ vs.\ $1.5\%$). Across 15 random split$\times$seed repeats (including \texttt{NO\_RULE} as $0\pp$), $T_{\text{con}}$ certifies $14/15$ vs.\ $13/15$ under $L_{\text{con}}$ ($+1.50 \pm 2.53\pp$, $10/15$ wins; $+1.03\pp$ across 13 doubly-certified runs) and averages $+0.45 \pm 1.04\pp$ under $L_{\text{harm}}$ while halving Primary $L_{\text{harm}}$ worst-task harm ($15\%$ vs.\ $30\%$) and lowering failed handoffs ($7.9\%$ vs.\ $13.2\%$). To rule out operating-point artifacts, Figure~\ref{fig:pareto_decomp}a--b sweeps the full matched realized-risk and stop-coverage Pareto frontiers across all 15 repeats: $T_{\text{con}}$ outperforms $T_{\text{inst}}$ consistently throughout the deployment operating zone, winning $+1.10\pp$--$+1.22\pp$ at matched $5\%$ $L_{\text{con}}$ risk ($12$--$14/15$ wins across \texttt{conf1} $2H$/$1H$ and \texttt{conf2} $2H$), $+2.01\pp$--$+2.09\pp$ at $\le 0.5\%$ counterfactual harm ($12/15$ wins; $L_{\text{harm}}$ AUP $14.54$ vs.\ $13.59$), and $+0.69\pp$--$+0.85\pp$ at matched $40\%$ stop coverage ($13$--$14/15$ wins), while overlapping at ultra-low coverage ($15\%$--$20\%$) and on quasi-static LIBERO (area under the $\le 5\%$ $L_{\text{con}}$ Pareto frontier, AUP$_5$: $6.29$ vs.\ $6.13$ $\piof$, $6.22$ vs.\ $6.20$ $\pio$, $4.57$ vs.\ $4.63$ $\oft$).

\paragraph{The physical mechanism.}
Inspecting checkpoints where $g_t \ne h(t)$ reveals why. On Meta-World, the $105$ unstable checkpoints where $g_t{=}1$ but a 30-step hold fails ($h(t){=}0$, $2.16\%$ of $g_t{=}1$, concentrated on spring-back/contact tasks such as \texttt{button-press-*}, \texttt{bin-picking}, \texttt{door-open}, and \texttt{plate-slide-*}) exhibit $10.1\times$ larger median end-effector displacement ($0.1275$ vs.\ $0.0126\text{\,m}$ on stable states). $T_{\text{con}}$ sharply lowers stop confidence on those moving states ($0.485$ vs.\ $0.571$ for $T_{\text{inst}}$) while also rescuing delayed-settling $g_t{=}0, h(t){=}1$ states ($16$ vs.\ $3$ under $L_{\text{con}}$). On quasi-static LIBERO, $g_t{=}1, h(t){=}0$ is rare ($0.49\%$--$1.16\%$, dominated by objects still held in the gripper at $2.4\times$--$7.6\times$ higher in-hand rate), so $T_{\text{con}}$ and $T_{\text{inst}}$ perform closely under matched $h$-LTT ($\pm 0.9\pp$), while $T_{\text{con}}$ still beats end-to-end $g$-calibrated $T_{\text{inst}}$ by $+3.50\pp^\ast$ on $\oft$ and reduces worst-task $L_{\text{harm}}$ harm ($\pio$: $20\%$ vs.\ $30\%$; $\oft$: $15\%$ vs.\ $20\%$).

\begin{table}[t]
 \centering
 \small
 \setlength{\tabcolsep}{3.3pt}
 \resizebox{\textwidth}{!}{%
 \begin{tabular}{llrrrrrl}
 \toprule
 \textbf{Benchmark / Setting} & \textbf{Compared Heads / Calibration} & \textbf{$T_{\text{con}}$ ($h(t)$)} & \textbf{Baseline} & \textbf{Paired Diff.} & \textbf{$L_{\text{con}}$ Risk} & \textbf{Max Task Harm} & \textbf{Physical Signature / Note} \\
 \midrule
 \multicolumn{8}{l}{\textit{Part A: Meta-World MT50 ($2H$, $n{=}1{,}000$): Hold-Consequence $T_{\text{con}}$ vs.\ Remaining-Time ($T$, $T_{\text{sust}}$) and Calibrated BCE ($P_{\text{hold}}$)}} \\
 Meta-World Primary $2H$ & $T_{\text{con}}$ vs.\ $T$ (matched $L_{\text{harm}}$ / Mondrian) & $+15.90\pp$ & $+5.10$ / $+3.20\pp$ & $\mathbf{+10.8}$ / $\mathbf{+12.7\pp}$ & 10.1 vs.\ 28.0\% & \textbf{15} vs.\ 80 / 40\% & $T$ fails on contact spring-back \\
 Meta-World Primary $2H$ & $T_{\text{con}}$ vs.\ $T_{\text{sust}}$ ($L_{\text{harm}}$; $L_{\text{con}}$: \texttt{NO\_RULE}) & $+15.90\pp$ & $+10.40\pp$ & $\mathbf{+5.50\pp}$ & --- & \textbf{15} vs.\ 40\% & Sustained $c_{\text{hold}}$ still misses $L_{\text{con}}$ \\
 Meta-World Primary $2H$ & $T_{\text{con}}$ vs.\ BCE $P_{\text{hold}}$ ($L_{\text{harm}}$ / Mondrian) & $+15.90\pp$ & $+14.90$ / $+14.20\pp$ & $+1.0$ / $+1.7\pp$ & 10.1 vs.\ 9.8\% & \textbf{15} vs.\ 30\% & Same $h(t)$ label $\Rightarrow$ similar gain \\
 \midrule
 \multicolumn{8}{l}{\textit{Part B: Controlled $h(t)$ vs.\ Instantaneous ``Done Now?'' $g_t$ ($T_{\text{inst}}$): Identical Features, Architecture, Splits, and $\alpha{=}0.05$ LTT}} \\
 Meta-World Primary $2H$ & $T_{\text{con}}$ vs.\ $T_{\text{inst}}$ (same $h$-$L_{\text{con}}$) & $+12.70\pp$ & $+9.60\pp$ & $\mathbf{+3.10\pp^\ast}$ & 3.1 / 1.5\% & \textbf{5} / 10\% & \multirow{4}{*}{\shortstack[l]{$105/4856$ ($2.16\%$) $g_1h_0$ + $110$ $g_0h_1$\\Med.\ EEF disp.\ $\mathbf{10.1\times}$ ($0.1275$ vs.\ $0.0126\text{\,m}$)\\$g_1h_0$ score: $0.485$ ($T_{\text{con}}$) vs.\ $0.571$ ($T_{\text{inst}}$)\\15-run $L_{\text{con}}$: $14/15$ vs.\ $13/15$; $L_h$ max $15\%$ vs.\ $30\%$}} \\
 Meta-World Primary $1H$ & $T_{\text{con}}$ vs.\ $T_{\text{inst}}$ (same $h$-$L_{\text{con}}$) & $+10.70\pp$ & $+7.80\pp$ & $\mathbf{+2.90\pp^\ast}$ & 2.8 / 1.2\% & \textbf{5} / 10\% & \\
 Meta-World Confirm $2H$ & $T_{\text{con}}$ vs.\ $T_{\text{inst}}$ (same $h$-$L_{\text{con}}$) & $+11.60\pp$ & $+6.70\pp$ & $\mathbf{+4.90\pp^\ast}$ & 2.6 / 1.4\% & 5 / 5\% & \\
 Meta-World Primary $2H$ & BCE $P_{\text{hold}}$ vs.\ $P_{\text{inst}}$ ($h$-$L_{\text{con}}$) & $+10.80\pp$ & $+6.20\pp$ & $\mathbf{+4.60\pp^\ast}$ & 3.5 / 5.3\% & 20 / 20\% & \\
 \midrule
 LIBERO $\piof$ Primary $2H$ & $T_{\text{con}}$ vs.\ $T_{\text{inst}}$ ($h$-$L_{\text{con}}$ / e2e $g$-$L_{\text{con}}$) & $+6.88\pp$ & $+6.75$ / $+6.75\pp$ & $+0.13\pp$ & 2.1 / 2.8\% & 5 / 5\% & $g_1h_0$ rare ($0.49\%$); in-hand $\mathbf{6.6\times}$ \\
 LIBERO $\pio$ Primary $2H$ & $T_{\text{con}}$ vs.\ $T_{\text{inst}}$ ($h$-$L_{\text{con}}$ / $h$-$L_{\text{harm}}$) & $+8.62$ / $+9.25\pp$ & $+9.50$ / $+9.63\pp$ & $-0.88^\ast$ / $-0.37\pp$ & \textbf{4.9} / 7.1\% & \textbf{20} / 30\% & $g_1h_0$ $1.16\%$; in-hand $\mathbf{2.4\times}$ \\
 LIBERO $\oft$ Primary $2H$ & $T_{\text{con}}$ vs.\ $T_{\text{inst}}$ ($h$-$L_{\text{con}}$ / e2e $g$-$L_{\text{con}}$) & $+8.50\pp$ & $+8.62$ / $+5.00\pp$ & $-0.13$ / $\mathbf{+3.50\pp^\ast}$ & 4.4 / 4.1\% & \textbf{15} / 20\% ($L_h$) & $g_1h_0$ $0.62\%$; in-hand $\mathbf{7.6\times}$ \\
 \bottomrule
 \end{tabular}%
 }
 \caption{\textbf{Supervision-objective comparison isolating 30-step physical hold labels $h(t)$ across all four VLAs.} Part~A compares $T_{\text{con}}$ against remaining-time ($T$, $T_{\text{sust}}$) and calibrated BCE ($P_{\text{hold}}$) on Meta-World. Part~B holds features, architectures, splits, and LTT budgets fixed under a unified refit protocol (explaining minor $\pm 1$--$2\pp$ offsets vs.\ Table~\ref{tab:live_main}) and swaps only $h(t)$ vs.\ instantaneous $g_t$; $^\ast$ denotes paired task-cluster bootstrap $p{<}0.05$.}
 \label{tab:gt_vs_ht}
\end{table}

\subsection{LTT Risk Audit, Mondrian Groups, and Braking Robustness}
\label{sec:exp_harm_dist}

Because LTT bounds risk with all episodes in the denominator ($\text{errors}/n$), Table~\ref{tab:ltt_calibration_audit} reports three companion numbers side by side: stop coverage (how often the rule fires), all-episode risk, and conditional failure among triggered stops ($\text{errors}/\text{stopped}$). For a one-sided binomial test at $\alpha{=}0.05$, even zero errors requires $n \ge 59$ calibration episodes at $\delta{=}0.05$ or $n \ge 45$ at $\delta{=}0.10$. Single-task certification ($10$--$12$ episodes/task) is therefore statistically underpowered. Instead, for \emph{Mondrian group-stratified LTT}, we test a pre-specified monotone conservative ordering directly on the full group calibration pool $C = C_1 \cup C_2$ at $\alpha{=}0.05, \delta{=}0.10$ (providing \emph{per-group} marginal guarantees $\Pr(R_g > \alpha) \le \delta$, distinct from simultaneous family-wise control across all groups; any uncertified group safely falls back to never stopping early). All four Meta-World difficulty tiers ($n{=}60$--$336 \ge 45$) and all four LIBERO suites ($n{=}100 \ge 45$) certify cleanly, keeping the full $+15.90\pp$ Meta-World gain while cutting overall harm from $1.70\% \to 1.20\%$ ($42/50$ tasks at $0\%$ harm). On LIBERO $\piof$, all $40/40$ tasks exhibit empirical harm $\le 5\%$ on the primary split ($20$ episodes/task), while the statistical LTT bound applies at the suite level.

\begin{table}[t]
 \centering
 \small
 \setlength{\tabcolsep}{3.4pt}
 \resizebox{\textwidth}{!}{%
 \begin{tabular}{llrrrrrrr}
 \toprule
 \textbf{Benchmark / Setting} & \textbf{Head / Subgroup (Loss)} & \textbf{Cal.\ $n$ ($\delta$)} & \textbf{Certified Rule} & \textbf{$H_{\text{test}}$ Stop Cov.} & \textbf{$H_{\text{test}}$ All-Ep Risk} & \textbf{$H_{\text{test}}$ Cond.\ Fail} & \textbf{Eval Stop Cov.} & \textbf{Eval Harm (All / Cond.) \& $L_{\text{con}}$ (All / Cond.\ Fail)} \\
 \midrule
 \multicolumn{9}{l}{\textit{Part A: Marginal Fixed-Sequence LTT (ranked on $C_1$, tested on $C_2$, audited on independent $H_{\text{test}}$ and primary eval split)}} \\
 LIBERO $\piof$ & $T_{\text{con}}$ ($L_{\text{con}}$) & $200/200$ ($0.10$) & $\tau{\ge}0.8, k{=}2$ (frozen) & 355 / 400 (88.8\%) & 2 / 400 (0.50\%) & 0.56\% & 91.4\% & 5/800 (0.63\% / 0.68\%); $L_{\text{con}}$ 1.9\% / 2.08\% \\
 LIBERO $\piof$ & $T$ ($L_T$) & $200/200$ ($0.10$) & $\text{rem}{\le}5, k{=}2$ (frozen) & 335 / 400 (83.8\%) & 11 / 400 (2.75\%) & 3.28\% & 93.8\% & 7/800 (0.88\% / 0.93\%); $L_{\text{con}}$ 4.1\% / 4.37\% \\
 LIBERO $\pio$ & $T_{\text{con}}$ ($L_{\text{con}}$) & $200/200$ ($0.10$) & $\tau{\ge}0.6, k{=}2, g$ (21/56) & 340 / 400 (85.0\%) & 13 / 400 (3.25\%) & 3.82\% & 91.5\% & 6/800 (0.75\% / 0.82\%); $L_{\text{con}}$ 4.6\% / 5.03\% \\
 LIBERO $\pio$ & $T$ ($L_T$) & $200/200$ ($0.10$) & $\text{rem}{\le}15, k{=}2, g$ (25/64) & 332 / 400 (83.0\%) & 8 / 400 (2.00\%) & 2.41\% & 90.3\% & 10/800 (1.25\% / 1.39\%); $L_{\text{con}}$ 5.0\% / 5.54\% \\
 LIBERO $\oft$ & $T_{\text{con}}$ ($L_{\text{con}}$) & $200/200$ ($0.10$) & $\tau{\ge}0.8, k{=}1$ (45/52) & 378 / 400 (94.5\%) & 8 / 400 (2.00\%) & 2.12\% & 98.8\% & 8/800 (1.00\% / 1.01\%); $L_{\text{con}}$ 5.3\% / 5.36\% \\
 LIBERO $\oft$ & $T$ ($L_T$) & $200/200$ ($0.10$) & $\text{rem}{\le}20, k{=}2$ (36/60) & 379 / 400 (94.8\%) & 9 / 400 (2.25\%) & 2.37\% & 98.1\% & 6/800 (0.75\% / 0.76\%); $L_{\text{con}}$ 4.1\% / 4.18\% \\
 Meta-World MT50 & $T_{\text{con}}$ ($L_{\text{con}}$) & $300/300$ ($0.05$) & $\tau{\ge}0.9, k{=}1$ (16/17) & 58 / 200 (29.0\%) & 4 / 200 (2.00\%) & 6.90\% & 33.9\% & 1/1000 (0.10\% / 0.29\%); $L_{\text{con}}$ 2.70\% / 7.96\% \\
 Meta-World MT50 & $T_{\text{con}}$ ($L_{\text{harm}}$) & $300/300$ ($0.10$) & $\tau{\ge}0.5, k{=}1$ (26/28) & --- & --- & --- & 52.4\% (live 52.0\%) & 1.70\% / 3.24\% (live 2.00\% / 3.85\%); Cond.\ $L_{\text{con}}$ 24.4\% \\
 \midrule
 \multicolumn{9}{l}{\textit{Part B: Mondrian Group-Stratified LTT (fixed conservative order on full $C{=}C_1{\cup}C_2$ at $\alpha{=}0.05, \delta{=}0.10$; zero-error min $n{=}45$; fallback = never stop)}} \\
 MT50 Easy (28 tasks) & $T_{\text{con}}$ ($L_{\text{harm}}$) & 336 ($0.10$) & \textbf{Certified} ($\tau{\ge}0.6, k{=}1$) & \multicolumn{5}{r}{\multirow{4}{*}{\shortstack[r]{Combined Primary $2H$ ($n{=}1{,}000$): $401/1{,}000$ ($+15.90\pp$)\\Overall harm $1.20\%$ ($12/1{,}000$); $42/50$ tasks $0\%$ harm; p95 $7.8\%$, max $15.0\%$}}} \\
 MT50 Medium (11 tasks) & $T_{\text{con}}$ ($L_{\text{harm}}$) & 132 ($0.10$) & \textbf{Certified} ($\tau{\ge}0.5, k{=}1$) & \multicolumn{5}{r}{} \\
 MT50 Hard (6 tasks) & $T_{\text{con}}$ ($L_{\text{harm}}$) & 72 ($0.10$) & \textbf{Certified} ($\tau{\ge}0.5, k{=}1$) & \multicolumn{5}{r}{} \\
 MT50 Very Hard (5 tasks) & $T_{\text{con}}$ ($L_{\text{harm}}$) & 60 ($0.10$) & \textbf{Certified} ($\tau{\ge}0.7, k{=}1$) & \multicolumn{5}{r}{} \\
 LIBERO Suites (4$\times$10) & $T_{\text{con}}$ ($L_{\text{harm}}$) & 100/suite ($0.10$) & All 4 suites certified & \multicolumn{5}{r}{$\piof$: $0/40$ tasks $>5\%$ (max $5.0\%$); $\pio$: $38/40$ zero; $\oft$: $33/40$ zero} \\
 \bottomrule
 \end{tabular}%
 }
 \caption{\textbf{LTT calibration, stop-coverage, and Mondrian group certification audit ($\alpha{=}0.05$).} \emph{All-Ep Risk} divides errors by all episodes $n$; \emph{Cond.\ Fail} divides errors by triggered stops only. Parenthetical fractions in \emph{Certified Rule} (e.g.\ $16/17$, $21/56$, $45/52$) denote certified / tested candidate rules along the $C_1$-ordered sequence on $C_2$. For $T_{\text{con}}$, normalized thresholds convert to raw head scores via $\theta = (1-\tau) S_{\text{con}}$ with $S_{\text{con}}{=}100$ on both benchmarks (e.g.\ Meta-World $\tau{\ge}0.9$ stops at $f_w(\phi_t){\le}10$, and $\tau{\ge}0.5$ at $f_w(\phi_t){\le}50$). On Meta-World $L_{\text{con}}$, $339/1{,}000$ stops yield $312$ stopped successes plus $37$ unstopped terminal successes ($349$ total, $27$ failed stops $= 2.70\%$ all-episode / $7.96\%$ conditional).}
 \label{tab:ltt_calibration_audit}
\end{table}

\paragraph{Per-task harm quantiles, $30{\leftrightarrow}60$-step hold transfer, and non-ideal braking.}
Two further stress tests confirm practical robustness (full tables in Appendix~\ref{app:audits}):
\begin{itemize}[leftmargin=1.5em,itemsep=2pt]
 \item \textbf{Per-task harm distribution (Appendix Table~\ref{tab:per_task_harm_full}):} On Meta-World MT50, conservative $T_{\text{con}}$ ($L_{\text{con}}$) keeps all $50/50$ tasks at $\le 5\%$ harm ($49/50$ at $0\%$). By contrast, remaining-time $T$'s $90\%$ worst-task harm is driven by $2/50$ outlier tasks (p90 $0.5\%$, p95 $5.0\%$), and per-task quantile timers ($q{=}0.80$) double worst-task harm ($30\%$ vs.\ $15\%$ for Mondrian $T_{\text{con}}$).
 \item \textbf{Hold duration and non-ideal braking (Appendix Table~\ref{tab:braking_hold60}):} On LIBERO $\pio$ ($n{=}400$; $20\text{\,Hz}$ control, $1.5\text{\,s}$ for 30 steps / $3.0\text{\,s}$ for 60 steps), training on 30-step holds transfers to 60-step evaluation holds with \textbf{zero loss} ($347/400$, $+8.00\pp$, $0$ harms under $L_{\text{con}}$; within $0.25\pp$ of training at 60 steps under $L_{\text{harm}}$). Replacing instant zero-velocity braking with $5$- or $10$-step linear velocity deceleration preserves \textbf{identical retention} ($363/400$, $0.00\pp$ drop), and adding $5$--$10$ steps of post-trigger delay costs only $0.25\pp$--$0.75\pp$. On live Meta-World MT50 ($n{=}500$ stratified across 50 tasks; $80\text{\,Hz}$ control, $0.375\text{\,s}$ for 30 steps / $0.75\text{\,s}$ for 60 steps), 30-step-trained $T_{\text{con}}$ ($L_{\text{con}}$) likewise retains $+11.6\pp$ at $1H$ ($108{\to}166/500$) and $+12.0\pp$ at $2H$ ($102{\to}162/500$) under 60-step evaluation holds.
\end{itemize}
\section{Shortcut, External-Vision, and VLM Controls}
\label{sec:controls}

To test whether internal VLA hidden states are truly better than simpler heuristics or external models, we evaluate timers, motion-stall detectors, task-ID shortcuts, external vision encoders, and zero-shot VLM judges under identical LTT calibration. Because conservative $L_{\text{con}}$ penalizes stopping on the $\sim 47\%$ of Meta-World episodes that never succeed, we also calibrate non-visual baselines under counterfactual-harm $L_{\text{harm}}$ for a fair comparison. Table~\ref{tab:revdef_ablations} organizes all controls into three groups.

\begin{table}[t]
 \centering
 \small
 \setlength{\tabcolsep}{3.3pt}
 \resizebox{\textwidth}{!}{%
 \begin{tabular}{llrrrr}
 \toprule
 \textbf{Control / Baseline ($\alpha{=}0.05$, unified 30-step hold, $2H$)} & \textbf{Extra Runtime} & \textbf{LIBERO $\piof$} & \textbf{LIBERO $\pio$} & \textbf{LIBERO $\oft$} & \textbf{Meta-World MT50} \\
 \midrule
 \multicolumn{6}{l}{\textit{Part A: Seen-Task Shortcuts, Motion Heuristics, External Vision, and Online VLM Judge}} \\
 Global Timer + LTT ($L_{\text{con}}$ / $L_{\text{harm}}$) & $0$ & \texttt{NO\_RULE} / $+5.75\pp$ & \texttt{NO\_RULE} / $+8.38\pp$ & $+6.25$ / $+7.00\pp$ & \texttt{NO\_RULE} / $+2.40\pp$ \\
 Per-Task Quantile Timer + LTT ($L_{\text{con}}$ / $L_{\text{harm}}$) & $0$ & \texttt{NO\_RULE} / $+6.12\pp$ & \texttt{NO\_RULE} / \texttt{NO\_RULE} & \texttt{NO\_RULE} / $+7.88\pp$ & \texttt{NO\_RULE} / $+10.70\pp^\star$ \\
 Motion-Stall Heuristic + LTT ($L_{\text{con}}$ / $L_{\text{harm}}$) & $0$ & $+5.00$ / $+6.00\pp$ & $+3.50$ / $+8.50\pp$ & $+5.00$ / $+4.37\pp$ & \texttt{NO\_RULE} / $+2.30\pp$ (n.s.) \\
 Nested \texttt{task-ID + $(t{-}q_{\text{task}})$ + proprio} ($L_{\text{harm}}$) & $0$ & $+5.25\pp$ (max 25\%) & $+7.12\pp$ (max 15\%) & $+4.88\pp$ (max 35\%) & $+10.00\pp$ (max 30\%) \\
 Proprioception Only (\texttt{state-only}, $L_{\text{con}}$) & $0$ & $+5.63\pp$ & $+4.62\pp$ & $+6.12\pp$ & \texttt{NO\_RULE} ($L_h$: \texttt{NO\_RULE}) \\
 VLA Hidden States Only (\texttt{feat-only}, $L_{\text{con}}$) & $0$ & $+6.75\pp$ & $+10.37\pp$ & $+8.50\pp$ & $+10.80\pp$ ($0$ harms) \\
 Success-Bank Cosine (\texttt{feat-LTT} / VLA-SCT kNN, $L_{\text{c}}$/$L_{\text{h}}$) & $<0.1\text{\,ms}$ & --- & $+2.13\pp$ ($1H$ live) & --- & \texttt{NO\_RULE} / $+11.2$--$12.9\pp$ (AUP$_5$ $0.45$) \\
 External 700M DINOv2+SigLIP + state ($L_{\text{con}}$) & $+13.4$--$30.6\text{\,ms}$ & $+5.37\pp$ & $\mathbf{+11.13\pp}$ & $+6.88\pp$ & $+8.80\pp$ ($L_h$: $+14.9\pp$) \\
 Compact 11.3M ResNet-18 + state ($L_{\text{con}}$ / $L_{\text{harm}}$) & $+1.27\text{\,ms}$ & --- & $+9.63$ / $+9.88\pp$ & --- & --- \\
 \textbf{Online Zero-Shot Qwen-27B Judge} (pre-spec.\ / post-hoc)$^\dagger$ & 34--43 VLM calls & $+0.9$ / $+4.8\pp$ & $+2.6$ / $+6.2\pp$ & --- & --- \\
 \midrule
 \multicolumn{6}{l}{\textit{Part B: Unseen Tasks (4/5-Fold Held-Out) and Cross-Suite Leave-One-Suite-Out (LOSO)}} \\
 Unseen Tasks: Proprioception Only (\texttt{state-only}) & $0$ & $+3.87\pp$ & $+4.88\pp$ & $-2.50\pp$ (26/46) & $+0.00\pp$ (0/0) \\
 Unseen Tasks: External 700M DINOv2+SigLIP + state & $+13.4$--$30.6\text{\,ms}$ & $+3.00\pp$ (27/3) & $+3.62\pp$ (38/9) & $+1.12\pp$ (30/21) & $+2.10\pp$ (23/2) \\
 Unseen Tasks: Internal \texttt{feat + state} (frozen $T_{\text{con,ho}}$) & $0$ & $\mathbf{+5.12\pp}$ (42/1) & $\mathbf{+3.87\pp}$ (32/1) & $\mathbf{+4.75\pp}$ (45/7) & $\mathbf{+5.10\pp}$ (live $+5.0\pp$) \\
 Cross-Suite LOSO: \texttt{state-only} vs.\ \texttt{feat-only} & $0$ & $-3.12$ vs.\ $\mathbf{+5.50\pp}$ & $-1.63$ vs.\ $\mathbf{+5.87\pp}$ & $-7.62$ vs.\ $-1.12\pp$ & --- \\
 \midrule
 \multicolumn{6}{l}{\textit{Part C: Removing Simulator Hold Branching (Offline VLM Distillation, Noisy Labels, Terminal Window)}} \\
 \textbf{Offline 27B VLM-Labeled $T_{\text{con}}$} (0 sim labels, VLM LTT) & \textbf{$<0.1\text{\,ms}$ CPU} & $\mathbf{+5.50\pp}$ ($0.4\%$H) & $\mathbf{+5.75 / +6.50\pp}$ & --- & --- \\
 Symmetric Noisy Hold Labels $\eta{=}5\%$ / $10\%$ ($L_{\text{harm}}$) & $0$ & $+3.25\pp$ / \texttt{NO\_RULE} & $+4.50\pp$ / \texttt{NO\_RULE} & $+4.37$ / $+2.75\pp$ & $\mathbf{+14.70}$ / $\mathbf{+10.60\pp}$ \\
 Branch-Free \texttt{terminal-window} (uses $g_T$ only) & $0$ & $+5.87\pp$ & $+6.25\pp$ & $+4.00\pp$ & $+1.50\pp$ (+20\%: $+3.0\pp$) \\
 \bottomrule
 \end{tabular}%
 }
 \caption{\textbf{Shortcut, external-vision, VLM-judge, and branch-free label controls on LIBERO ($n{=}800$, except $^\dagger$online 27B $\pio$ Primary $n{=}781$) and Meta-World MT50 ($n{=}1{,}000$).} $^\star$Under identical $L_{\text{harm}}$ LTT calibration on seen Meta-World tasks, the per-task quantile timer reaches $+10.70\pp$ ($51.3\%$ failed stops; Table~\ref{tab:w3_w5_decomp}); a fixed $q{=}0.80$ heuristic timer reaches $+15.70\pp$ but requires task IDs, stops into failure on $46.3\%$ of episodes ($L_{\text{con}}$ risk), doubles worst-task harm ($30\%$ vs.\ $15\%$), fails $L_{\text{con}}$ everywhere, and cannot run when task IDs are unknown. Offline 27B VLM-labeled $T_{\text{con}}$ trains and calibrates strictly from Qwen-27B answers ($\theta{=}-2$; Confirm split: $+6.12\pp$ $\piof$, $+6.75$--$+7.00\pp$ $\pio$).}
 \label{tab:revdef_ablations}
\end{table}

\subsection{Timers, Matched-Calibration Information Decomposition, and Success Memory Banks}
Simple timing rules and motion heuristics fall short across settings. Global timers fail conservative $L_{\text{con}}$ certification on $3/4$ VLAs (\texttt{NO\_RULE}) and reach only $+2.40\pp$ on Meta-World under $L_{\text{harm}}$; even on LIBERO where known-$H$ timers recover $+5.75\pp$--$+8.38\pp$ at $2H$, they cannot safely speed up $1H$ rollouts or adapt when $H$ is unknown. Motion-stall heuristics reach $+3.5\pp$--$+5.0\pp$ on quasi-static LIBERO $2H$ (roughly half of $T_{\text{con}}$), but fail to significantly beat standard $1H$ on any VLA or certify on Meta-World ($+2.30\pp$ n.s.).

\begin{figure}[t]
 \centering
 \includegraphics[width=\textwidth]{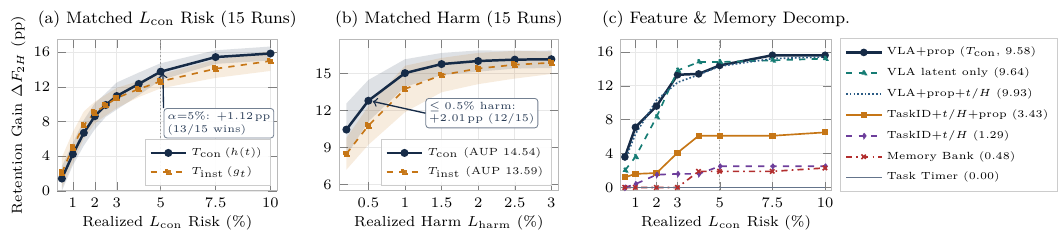}
 \caption{\textbf{Matched-risk Pareto frontiers and feature/memory decomposition on Meta-World MT50 (Primary $2H$, $n{=}1{,}000$).} \textbf{(a)} Across 15 split$\times$seed repeats (shaded $\pm 1\sigma$), $T_{\text{con}}(h(t))$ outperforms $T_{\text{inst}}(g_t)$ across the deployment risk regime ($+1.12 \pm 1.02\pp$ at matched $\alpha{=}5\%$ $L_{\text{con}}$, $13/15$ wins; $+1.10\pp$ $1H$ $12/15$, $+1.22\pp$ Confirm $14/15$; $+0.69$--$+0.85\pp$ at matched $40\%$ stop coverage, $13$--$14/15$ wins). \textbf{(b)} Under matched counterfactual harm, $T_{\text{con}}$ leads by $+2.01 \pm 1.82\pp$ at $\le 0.5\%$ harm ($12/15$ wins; AUP $14.54$ vs.\ $13.59$). \textbf{(c)} Under identical matched-risk evaluation, task-ID-free VLA latents (AUP$_5$ $9.58$--$9.64$) outperform \texttt{TaskID+$t/H$+proprio} ($3.43$), \texttt{TaskID+$t/H$} ($1.29$), VLA-SCT-style cosine memory banks ($0.48$), and per-task quantile timers ($0.00$), while adding $t/H$ to VLA latents barely shifts the curve ($9.93$).}
 \label{fig:pareto_decomp}
\end{figure}

To cleanly separate visual--language understanding from task identity and elapsed time under identical LTT calibration and matched realized-risk budgets, Figure~\ref{fig:pareto_decomp}c and Table~\ref{tab:w3_w5_decomp} compare six feature sets and five VLA-SCT-style training-free cosine success-memory-bank variants on Meta-World Primary $2H$:
\begin{itemize}[leftmargin=1.5em,itemsep=2pt]
 \item \textbf{Matched-calibration information decomposition:} Under identical LTT calibration, the per-task quantile timer fails $L_{\text{con}}$ (\texttt{NO\_RULE}, AUP$_5$ $0.00$) and trails $T_{\text{con}}$ by $4.5\pp$ under $L_{\text{harm}}$ ($+10.70\pp$ with $51.3\%$ failed stops vs.\ $+15.20\pp$ with $7.9\%$). Training the exact same stop head on \texttt{TaskID+$t/H$} and \texttt{TaskID+$t/H$+proprio} reaches only AUP$_5$ $1.29$ and $3.43$ ($+1.20\pp$/$+1.60\pp$ $L_{\text{con}}$), whereas task-ID-free \texttt{VLA latent only} jumps to \textbf{AUP$_5$ $9.64$} ($+13.80\pp$ $L_{\text{con}}$). Appending $t/H$ to \texttt{VLA+proprio} shifts AUP$_5$ by only $+0.35$ ($9.58{\to}9.93$, while lowering $L_{\text{con}}$ to $+12.20\pp$), proving that VLA latents encode physical task completion directly rather than elapsed-time shortcuts. On 5-fold unseen Meta-World tasks ($L_{\text{harm}}$), \texttt{TaskID+$t/H$+proprio} drops to $-1.60\pp$ whereas \texttt{VLA+proprio} retains $+4.20\pp$. Even against a nested shortcut given explicit per-task quantile offsets $(t - q_{\text{task}})$, $T_{\text{con}}$ wins on $3/4$ VLAs ($\pio$ $+2.62\pp$, $\oft$ $+3.00\pp$, Meta-World $+5.90\pp$) and cuts $\piof$ harm $5.4\times$.
 \item \textbf{VLA-SCT-style success memory banks:} Across five cosine similarity banks (per-task/global kNN-$1$/$5$ and centroids built on either $g_t$ or $h(t)$), all $5/5$ fail strict $L_{\text{con}}$ certification (\texttt{NO\_RULE}, AUP$_5$ $0.29$--$0.48$, $20\times$--$33\times$ below $T_{\text{con}}$) and trail $T_{\text{con}}$ under $L_{\text{harm}}$ ($+6.9\pp$--$+12.9\pp$ with $25\%$--$50\%$ worst-task harm), because raw feature similarity does not separate settled from unsettled contacts.
\end{itemize}

\begin{table}[t]
 \centering
 \small
 \setlength{\tabcolsep}{3.3pt}
 \resizebox{\textwidth}{!}{%
 \begin{tabular}{llrrrrrrr}
 \toprule
 \textbf{Group} & \textbf{Method / Representation (Identical LTT Calibration)} & \textbf{$L_{\text{con}}$ $\Delta$} & \textbf{$L_{\text{harm}}$ $\Delta$ ($L_{\text{con}}$ / Cond.\ Fail)} & \textbf{Mondrian $\Delta$} & \textbf{Matched $L_{\text{con}}{\le}3\%$} & \textbf{Matched $L_{\text{harm}}{\le}1\%$} & \textbf{AUP$_5$} & \textbf{AUP$_{3\text{h}}$} \\
 \midrule
 \multirow{6}{*}{\shortstack[l]{Information\\Decomp.}}
 & Per-task quantile timer (requires task ID) & \texttt{NO\_RULE} & $+10.70\pp$ (51.3\% / 59.7\%) & $+12.20\pp$ & $0.0\pp$ & $0.0\pp$ & 0.00 & 6.82 \\
 & \texttt{TaskID + $t/H$} (MLP/Ridge, $d{=}51$) & $+1.20\pp$ & $+2.50\pp$ (4.3\% / 17.9\%) & $+1.20\pp$ & $+1.6\pp$ & $+1.6\pp$ & 1.29 & 1.66 \\
 & \texttt{TaskID + $t/H$ + proprio} ($d{=}55$; 5F unseen $-1.60\pp$) & $+1.60\pp$ & $+4.70\pp$ (4.8\% / 16.5\%) & $+5.10\pp$ & $+4.1\pp$ & $+6.1\pp$ & 3.43 & 5.98 \\
 & \textbf{VLA latent only} (no task ID, no $t/H$, $d{=}1920$) & $\mathbf{+13.80\pp}$ & $+14.70\pp$ (12.1\% / 24.0\%) & $\mathbf{+15.30\pp}$ & $\mathbf{+13.8\pp}$ & $\mathbf{+14.8\pp}$ & \textbf{9.64} & \textbf{14.62} \\
 & \textbf{VLA latent + proprio ($T_{\text{con}}$, ours; 5F unseen $+4.20\pp$)} & $+12.70\pp$ & $\mathbf{+15.20\pp}$ (\textbf{7.9\% / 17.0\%}) & $+14.70\pp$ & $+13.3\pp$ & $\mathbf{+14.8\pp}$ & 9.58 & 14.31 \\
 & \texttt{VLA latent + proprio + $t/H$} ($d{=}1925$) & $+12.20\pp$ & $+15.70\pp$ (12.0\% / 23.5\%) & $+15.70\pp$ & $+12.4\pp$ & $\mathbf{+14.8\pp}$ & 9.93 & 14.74 \\
 \midrule
 \multirow{5}{*}{\shortstack[l]{VLA-SCT\\Memory\\Banks}}
 & Per-task cosine kNN-5 ($g_t$ success bank; max harm 45\%) & \texttt{NO\_RULE} & $+11.20\pp$ (24.7\% / 41.9\%) & --- & $0.0\pp$ & $+6.4\pp$ & 0.45 & 8.12 \\
 & Per-task cosine kNN-1 ($g_t$ success bank; max harm 30\%) & \texttt{NO\_RULE} & $+12.90\pp$ (19.3\% / 35.6\%) & --- & $0.0\pp$ & $+5.5\pp$ & 0.29 & 7.71 \\
 & Per-task cosine centroid ($g_t$ bank; max harm 50\%) & \texttt{NO\_RULE} & $+6.90\pp$ (46.2\% / 60.4\%) & --- & $+0.3\pp$ & $+12.0\pp$ & 0.39 & 10.93 \\
 & Global cosine kNN-5 ($g_t$ success bank; max harm 45\%) & \texttt{NO\_RULE} & $+11.20\pp$ (24.7\% / 41.9\%) & --- & $0.0\pp$ & $+6.4\pp$ & 0.45 & 8.12 \\
 & Per-task cosine kNN-5 ($h(t)$ hold bank; max harm 25\%) & \texttt{NO\_RULE} & $+10.80\pp$ (22.3\% / 40.0\%) & --- & $0.0\pp$ & $+6.5\pp$ & 0.48 & 7.66 \\
 \bottomrule
 \end{tabular}%
 }
 \caption{\textbf{Matched-calibration information decomposition and VLA-SCT-style success-memory-bank audit on Meta-World MT50 (Primary $2H$, $n{=}1{,}000$).} All arms share identical train/val/calibration splits, LTT budgets ($\alpha{=}0.05$), and 30-step hold evaluation. \emph{AUP$_5$} and \emph{AUP$_{3\text{h}}$} report normalized areas under the retention-gain Pareto frontier up to $5\%$ realized $L_{\text{con}}$ risk and $3\%$ realized $L_{\text{harm}}$, respectively.}
 \label{tab:w3_w5_decomp}
\end{table}

\subsection{Online 27B VLM Judge vs.\ Zero-Branching VLM Distillation}
Can an offline multimodal VLM judge (Qwen-27B, scoring task sub-conditions every 20 steps) replace simulator hold branching on LIBERO $\piof$ and $\pio$? We test two deployment modes:
\begin{itemize}[leftmargin=1.5em,itemsep=3pt]
 \item \textbf{Running the 27B VLM online as a stopper:} Calibrating the 27B judge on the identical training pool under $L_{\text{con}}$ ($n{=}800$ on $\piof$, $n{=}781$ valid paired scenes on $\pio$ Primary; $n{=}800$ on Confirm) trails $T_{\text{con}}$ by $5.8\pp$--$7.6\pp$ under the pre-specified selection rule ($+0.9\pp$ $\piof$, $+2.6\pp$ $\pio$), and still lags by $1.9\pp$--$4.3\pp$ even under a post-hoc rule tuned for coverage ($+4.8\pp$ / $+6.2\pp$), while calling the 27B model 34--43 times per episode.
 \item \textbf{Distilling offline 27B labels into $T_{\text{con}}$ (zero simulator labels, zero online VLM calls):} Across $29{,}760$ training checkpoints, offline 27B binary answers ($\theta{=}-2$) have $16.4\%$--$16.9\%$ real asymmetric error vs.\ true 30-step holds ($87\%$--$88\%$ precision, $75\%$--$76\%$ recall). Training $T_{\text{con}}$ \emph{and} calibrating LTT purely on those noisy 27B labels (auditing true 30-step hold risk on held-out rollouts) recovers \textbf{$+5.50\pp$} on $\piof$ ($723/800$, $0.4\%$ true harm, $3.0\%$ true $L_{\text{con}}$ risk; Confirm: $+6.12\pp$) and \textbf{$+5.75\pp$ ($L_{\text{con}}$) / $+6.50\pp$ ($L_{\text{harm}}$)} on $\pio$ (Confirm: $+6.75$--$+7.00\pp$, $1.1\%$--$1.5\%$ true harm). Offline distillation recovers $60\%$--$83\%$ of simulator-branching gains at $<0.1\text{\,ms}$ runtime latency and beats running the same 27B VLM live under the pre-specified rule.
 \item \textbf{Zero-branching single random pause-and-verify on Meta-World:} On real hardware where simulator rollbacks are unavailable, executing a single random-time 30-step pause-and-verify per rollout yields one unbiased $(s_t, h(t))$ label per trajectory for training $T_{\text{con}}$ and calibrating $L_{\text{con}}$ without any branching. Simulating this exact constraint on Meta-World across 5 random sampling seeds certifies $5/5$ $L_{\text{con}}$ rules at $2.1\%$--$2.7\%$ realized risk, scaling smoothly from $+1.66 \pm 0.93\pp$ at $650$ single-pause training labels (13/task) to $+3.56 \pm 1.12\pp$ at $1{,}300$ labels and $+6.46 \pm 2.13\pp$ at $2{,}600$ labels ($20\%$ of full simulator branching).
\end{itemize}

\subsection{Internal VLA Latents vs.\ External Vision Encoders and Unseen Tasks}
On seen tasks, both a frozen 700M DINOv2~\cite{oquab2024dinov2}+SigLIP~\cite{zhai2023siglip} vision stack ($+13.4$--$30.6\text{\,ms/check}$) and a compact 11.3M ResNet-18~\cite{he2016resnet} classifier ($+1.27\text{\,ms/check}$, $+9.63$/$+9.88\pp$ on $\pio$) match internal VLA features. Reusing native VLA latents therefore eliminates the need to deploy a second visual backbone.

On held-out unseen tasks (where the stop head has never seen those tasks), native VLA prefix features already fuse visual state with the language instruction inside the policy forward pass. They yield consistent positive gains across all four policy--benchmark pairs ($+5.12\pp$ $\piof$, $+3.87\pp$ $\pio$, $+4.75\pp$ $\oft$, $+5.10\pp$ Meta-World) and strong cross-suite LOSO transfer ($+5.50\pp$ $\piof$, $+5.87\pp$ $\pio$; $\oft$ action-slot latents yield $-1.12\pp$ LOSO). Vision-only 700M DINOv2+SigLIP drops across all four pairs ($+3.00\pp$, $+3.62\pp$, $+1.12\pp$ n.s., $+2.10\pp$). Proprioception alone achieves strong unseen LIBERO $\piof$/$\pio$ kinematics ($+3.87$/$+4.88\pp$) but collapses on $\oft$ unseen ($-2.50\pp$), Meta-World unseen ($+0.00\pp$), and every LIBERO cross-suite LOSO split ($-1.63\pp$ to $-7.62\pp$).
\section{Teaching VLAs to Stop: Policy-Weight Internalization and Dual-Line Synergy}
\label{sec:training}

We now turn to the second and third pillars of our framework: \emph{how to internalize autonomous stopping directly into a VLA's own policy weights} via three-segment teacher-action anchoring, oracle-free stop distillation, and hysteresis LTT, and \emph{how training-time internalization and inference-time frozen stopping compose synergistically}. Because suite-tuned $1H$ cut-offs act like an external timer oracle, testing internalized checkpoints across $2H$ and $3H$ directly measures whether the policy itself preserves completed states without relying on a pre-tuned timeout or external runtime monitor.

\subsection{Label-Timing Asymmetry, Teacher-Action Anchoring, and Distilled Stop Training (LIBERO)}
\label{sec:libero_training}

\begin{figure}[t]
 \centering
 \includegraphics[width=\textwidth]{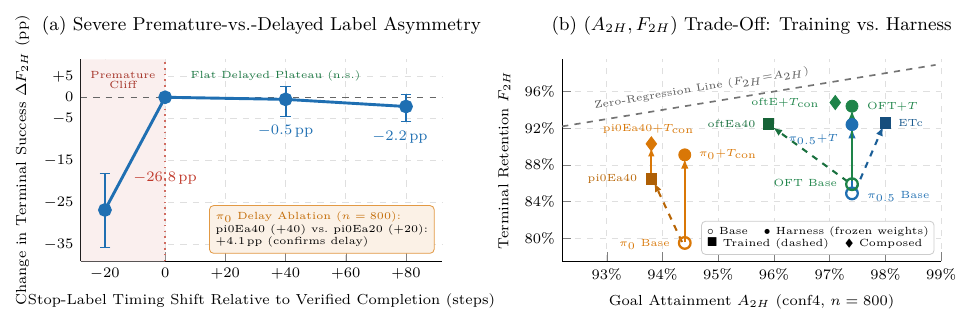}
 \caption{\textbf{Asymmetric stop-label timing and attainment--retention trade-off on LIBERO.} \textbf{(a)} Premature $-20$-step stop labels cost $-26.8\pp$ on $\piof$, vs.\ $-0.5\pp$ for $+40$-step delay. \textbf{(b)} Pre-stop attainment $A_{2H}$ vs.\ terminal retention $F_{2H}$ on Primary ($n{=}800$): frozen-backbone stopping leaves policy weights untouched ($0.6\%$--$1.25\%$ paired harm), whereas unanchored LoRA fine-tuning on $\pio$ loses attainment until teacher-action anchoring and $+40$-step delay (\texttt{pi0Ea40}) restore it.}
 \label{fig:tradeoff}
\end{figure}

\paragraph{Why stop-label timing is strongly asymmetric.}
Figure~\ref{fig:tradeoff}a reveals a sharp asymmetry when training stop fine-tuned policies on $\piof$: shifting stop demonstrations \textbf{20 steps too early} cuts terminal success by \textbf{$-26.8\pp$}, whereas delaying them by \textbf{$+40$ steps} costs only \textbf{$-0.5\pp$}. Early stop labels teach the arm to release before finishing the task, whereas delayed labels let manipulation settle cleanly before holding still. This asymmetry directly motivates our $+40$-step delayed hold construction (\texttt{Ea40}).

\paragraph{Progressive anchoring ladder and oracle-free distillation.}
Table~\ref{tab:training_comp} summarizes multi-seed, $3H$, 4-fold unseen-task, and zero-shot composition results across $\piof$, $\pio$, and $\oft$ on the identical 1,920-rollout training pools under the unified 30-step hold endpoint. On $\pio$, naive unanchored stop fine-tuning (\texttt{pi0E}) drops attainment sharply from $755 \to 698$ across all four tested LoRA hyperparameter configurations (Appendix Tables~\ref{tab:failure_anatomy}--\ref{tab:lora_hparams}). Moving along a single progressive ladder on Primary $2H$ ($n{=}800$, native) isolates both parts of our training design:
\begin{enumerate}[leftmargin=1.5em,itemsep=2pt]
 \item \textbf{Naive unanchored stop SFT (\texttt{pi0E}):} retains only $626/800$ episodes ($56$ early releases, $38$ pre-goal drifts).
 \item \textbf{Adding three-segment teacher-action anchoring (\texttt{pi0Ea}):} lifts retention to $653/800$ ($+3.4\pp$, restoring attainment $698 \to 725$ and cutting pre-goal drift $38 \to 23$ and early releases $56 \to 43$).
 \item \textbf{Adding the $+40$-step delayed hold (\texttt{pi0Ea40}):} raises retention further to $693/800$ ($+5.0\pp$ over \texttt{pi0Ea}, lifting attainment to $750$ and cutting early releases $43 \to 21$; compared against unanchored delayed \texttt{pi0E40} at $659/800$, anchoring independently adds $+4.3\pp$).
\end{enumerate}
On backbones that do not suffer attainment drift under fine-tuning, simpler immediate or distilled stop segments suffice ($\piof$ anchored \texttt{Ea40} vs.\ unanchored \texttt{Ep40}: $+0.1\pp$; $\oft$: $-0.6\pp$). Replacing simulator completion timestamps with frozen $T_{\text{con}}$ triggers (\texttt{ETc}) or offline Qwen-27B judgments (\texttt{E27}) removes oracle supervision during policy training as well, reaching $+6.9\pp$/$+9.4\pp$ on seen $\piof$ and transferring cleanly to 4-fold unseen tasks (\texttt{ETcho}: $+4.4\pp$ Primary, $+6.5\pp$ Confirm; \texttt{E27ho}: $+7.6\pp$ Confirm).

\begin{table}[t]
 \centering
 \small
 \setlength{\tabcolsep}{3.2pt}
 \resizebox{\textwidth}{!}{%
 \begin{tabular}{llrrrrl}
 \toprule
 \textbf{VLA} & \textbf{Training / Composition Method (Code ID)} & \textbf{Split ($n$)} & \textbf{$\Delta$ vs.\ $2H$} & \textbf{$\Delta$ vs.\ $1H$ Base} & \textbf{LoRA $-$ Frozen} & \textbf{Key Finding} \\
 \midrule
 \multirow{3}{*}{$\piof$}
 & Distilled Stop (\texttt{ETc}, 2-seed / Confirm) & Prim./Conf.\ (1600) & $+6.9$ / $+9.4\pp$ & $+0.9\pp$ & $+0.3\pp$ ($T$) & Horizon-agnostic ($3H$: $+9.3\pp$); anchoring $+0.1\pp$ \\
 & 4-Fold Unseen Tasks (\texttt{ETcho}) & Prim./Conf.\ (800) & $\mathbf{+4.4}$ / $\mathbf{+6.5\pp}$ & --- & --- & Passes both splits (27B \texttt{E27ho} Conf.: $+7.6\pp$) \\
 & Zero-Shot Composition (\texttt{ETc} + $T_{\piof}$) & \texttt{libero\_10} (200) & --- & --- & $171$ vs.\ $167$ & $+3.0\pp$ live vs.\ \texttt{ETc}; $-48\%$ wall-clock \\
 \midrule
 \multirow{4}{*}{$\pio$}
 & Anchored +40 Stop (\texttt{pi0Ea40}, 2-seed / Confirm) & Prim./Conf.\ (1600) & $+7.2$ / $+5.8\pp$ & $+0.2\pp$ & $-2.8\pp$ ($T_{\text{con}}$) & $626{\to}653$ ($+3.4$) ${\to}693$ ($+5.0\pp$); $3H$ $+9.6\pp$ \\
 & 4-Fold Unseen Tasks (plain / anchored) & Prim./Conf.\ (800) & $+1.1$ / $+2.9\pp$ & --- & --- & Misses Primary; anchored passes Confirm ($+4.5\pp$) \\
 & Zero-Shot Composition (\texttt{pi0Ea40} + $T_{\text{con}}$) & \texttt{libero\_10} (200) & --- & --- & $146$ vs.\ $156$ & $+15.0\pp$ live vs.\ \texttt{pi0Ea40}; $-56\%$ wall-clock \\
 & Joint Term.\ Head (\texttt{pi0Ea40d}, $>0.5$ / \texttt{JT*}) & Primary (800) & $-7.4$ / $\mathbf{+10.5\pp}$ & --- & --- & Fails natively; post-hoc LTT ($k{=}2,\lambda{=}0.95$) works \\
 \midrule
 \multirow{3}{*}{$\oft$}
 & Immediate Stop (\texttt{oftE}, 2-seed / Confirm) & Prim./Conf.\ (1600) & $+8.4$ / $+8.0\pp$ & $\mathbf{+3.8\pp}$ & $-0.4\pp$ ($T_{\text{con}}$) & $1H$ fixed-hold $+3.0\pp$ n.s.; $3H$ \texttt{oftEa40} $+8.4\pp$ \\
 & 4-Fold Unseen Tasks (\texttt{oftE40ho}) & Prim./Conf.\ (800) & $+2.2$ / $\mathbf{+3.3\pp}$ & --- & --- & Split-dependent unseen transfer \\
 & Zero-Shot Composition (\texttt{oftE} + $T_{\text{con}}$) & \texttt{libero\_10} (200) & --- & --- & $185$ vs.\ $185$ & $+6.0\pp$ live vs.\ \texttt{oftE}; $-18\%$ wall-clock \\
 \bottomrule
 \end{tabular}%
 }
 \caption{\textbf{Training-time stop internalization and dual-line zero-shot composition on LIBERO (2-seed merged where available).} Column 5 compares fine-tuned $2H$ against Base stopped at native $1H$; Column 6 gives paired $\text{LoRA} - (\text{Base}+\text{Stop Head})$ under unified 30-step holds (Base+Stop Head counts: $\piof$ $739$ $T$ / $732$ $T_{\text{con}}$, $\pio$ $714$ $T_{\text{con}}$, $\oft$ $750$ $T_{\text{con}}$ / $755$ $T$). None of the 28 paired LoRA-vs-Frozen comparisons reaches significance (minimum $p{=}0.10$).}
 \label{tab:training_comp}
\end{table}

\paragraph{Joint termination heads still require LTT hysteresis calibration.}
Training an 8th termination output directly inside $\pio$ on the identical \texttt{pi0Ea40} frames (\texttt{pi0Ea40d}, $0.868$ step AUROC) fails at threshold $>0.5$ ($272$ premature stops, $-7.4\pp$ vs.\ Base) and under single-threshold LTT. Only after applying our post-hoc consecutive-check LTT rule ($\lambda{=}0.95, k{=}2$, denoted \texttt{JT*}) does it jump to $+10.5\pp$ vs.\ Base ($+3.1\pp$ over \texttt{pi0Ea40}), demonstrating that explicit risk calibration remains essential even when termination is learned end-to-end. Across all 28 paired comparisons of $\text{LoRA} - (\text{Base}+\text{Stop Head})$ on seen LIBERO splits (native and hold endpoints, Primary and Confirm), none reaches statistical significance (minimum $p{=}0.10$; point differences span $-3.1\pp$ to $+1.1\pp$, which does not establish statistical equivalence). Relative to stopping Base at known $1H$, fine-tuning adds no significant gain on $\pio$ ($+0.2\pp$) or $\piof$ ($+0.9\pp$), while on $\oft$ it is significant against native-$H$ stopping ($+3.8\pp$) and non-significant against $1H$ 30-step fixed-hold ($+3.0\pp$ n.s.). Thus, anchored and distilled stop fine-tuning provides a self-contained single-checkpoint mechanism that stabilizes post-completion motion across horizons ($+8.4\pp$--$+9.6\pp$ at $3H$) without an external runtime monitor (while emitting an explicit episode-exit flag only when paired with a runtime head).

\subsection{Dual-Line Synergy and Negative Boundary}
\label{sec:dual_line_synergy}

Rather than viewing inference-time stopping and training-time policy internalization as competing baselines, our results show that they serve complementary deployment roles and reinforce each other in two concrete directions:
\begin{enumerate}[leftmargin=1.5em,itemsep=2pt]
 \item \textbf{Inference-to-training distillation (\texttt{Harness $\to$ Train}):} Frozen $T_{\text{con}}$ provides oracle-free stop labels to train self-contained \texttt{ETc} checkpoints (recovering $+6.9\pp$/$+9.4\pp$ seen and $+4.4\pp$/$+6.5\pp$ unseen on $\piof$ without simulator timestamps).
 \item \textbf{Zero-shot dual-line composition (\texttt{Train + Harness}):} Even after a VLA has been fine-tuned to hold still, attaching a base-trained stop head \emph{zero-shot} onto its LoRA-adapted hidden states ($T_{\text{con}}$ on $\pio$/$\oft$; $T_{\piof}$ on $\piof$; Table~\ref{tab:training_comp}) incurs zero transfer drop ($0.00\pp$--$+0.25\pp$), rescues residual long-horizon \texttt{libero\_10} regressions ($+15.0\pp$ on \texttt{pi0Ea40}, $+6.0\pp$ on \texttt{oftE}, $+3.0\pp$ on \texttt{ETc}), trims end-to-end rollout wall-clock time by $18\%$--$56\%$, and restores explicit calibrated termination.
\end{enumerate}

\paragraph{Negative boundary: blind mid-episode resampling.}
Can the same lightweight monitoring interface also repair \emph{pre-goal} failures by blindly resampling a fresh flow-matching action chunk mid-episode? Across $3{,}320$ live rollouts on fine-tuned $\pio$ (Figure~\ref{fig:neg_correction}; full audit in Appendix Table~\ref{tab:negative_correction}), the answer is no. Whereas a calibrated stop-only rule (\texttt{S2}) rescues post-success regressions at $>10{:}1$ rescue-to-harm ($20/2$), blind mid-episode resampling trades rescues and harms at roughly $1{:}1$ (net change $-1.25\pp$ to $+0.88\pp$, with selective recovery AUROC $0.382$--$0.431 < 0.5$). Stopping works because post-success states are already solved and only need preservation, whereas pre-goal errors require informed corrective actions.

\begin{figure}[t]
 \centering
 \includegraphics[width=\textwidth]{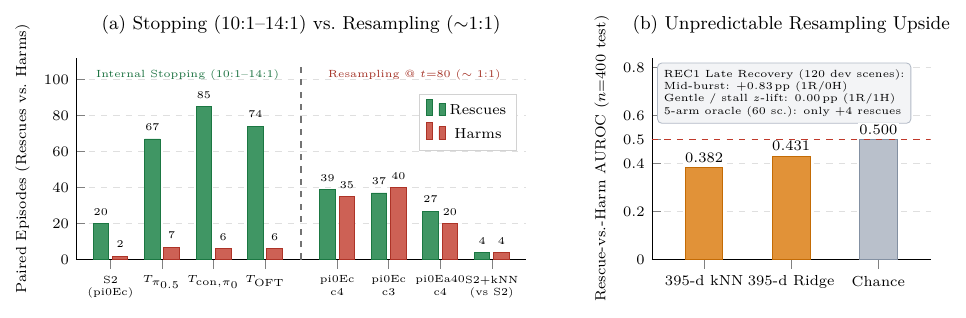}
 \caption{\textbf{Negative boundary: stopping vs.\ blind mid-episode resampling on fine-tuned $\pio$ ($3{,}320$ live rollouts).} Stopping rescues post-success regression at $>10{:}1$ rescue-to-harm, whereas blind resampling trades rescues and harms near $1{:}1$.}
 \label{fig:neg_correction}
\end{figure}
\section{Practical Guide, Related Work, Limitations, and Conclusion}
\label{sec:discussion}

\subsection{Practical Deployment Guide}
Our measurements across 90 tasks, four VLAs, and both inference-side and training-side paradigms point to three clear engineering choices:
\begin{enumerate}[leftmargin=1.5em,itemsep=4pt]
 \item \textbf{Default for frozen policies and unseen tasks: Frozen VLA + $T_{\text{con}}$ + LTT.} Whenever policy weights should stay fixed, task IDs are unavailable at runtime, or tasks involve dynamic settling, tap native VLA hidden states ($<0.1\text{\,ms}$ on CPU, zero extra Transformer FLOPs), supervise $T_{\text{con}}$ on 30-step physical holds, and calibrate via LTT ($\alpha{=}0.05$). Choose conservative $L_{\text{con}}$ when downstream handoffs demand minimal failed stops ($0.1\%$ harm and $7.96\%$ conditional failure on Meta-World; $2.08\%$--$5.36\%$ conditional failure on LIBERO), and counterfactual $L_{\text{harm}}$ (or Mondrian tiers) when higher recall and compute-saving early aborts are desired.
 \item \textbf{Self-contained single-checkpoint deployment: Teacher-Anchored / Distilled LoRA (\texttt{Ea40} / \texttt{ETc} / \texttt{JT*}).} When deploying a single checkpoint without a runtime monitor on a known manipulation suite, monitor pre-stop attainment closely. Pair three-segment teacher-action anchoring with a $+40$-step delayed hold on backbones that drift under fine-tuning ($\pio$, lifting retention $626{\to}653{\to}693/800$); oracle-free distillation (\texttt{ETc} from $T_{\text{con}}$ or \texttt{E27} from a 27B VLM) removes simulator timestamps while transferring cleanly to unseen tasks, and any jointly trained termination output requires hysteresis LTT calibration (\texttt{JT*}).
 \item \textbf{Best of both on long horizons: Zero-shot dual-line composition.} Mounting a base-trained frozen stop head zero-shot onto a stop fine-tuned checkpoint ($T_{\text{con}}$ on $\pio$/$\oft$; $T_{\piof}$ on $\piof$) requires no retraining, incurs zero transfer drop, cuts $18\%$--$56\%$ of rollout wall-clock time, and rescues $+3\pp$--$+15\pp$ on long-horizon \texttt{libero\_10} tasks.
\end{enumerate}

\subsection{Related Work}
\paragraph{VLA policies and explicit termination primitives.}
Modern visuomotor policies~\cite{chi2023diffusion,zhao2023act} and generalist VLAs trained on large cross-embodiment corpora~\cite{oxe2024,rt2,octo2024} span parallel-decoding VLM backbones ($\oft$~\cite{openvla_oft}, OpenVLA~\cite{openvla}) and flow-matching~\cite{lipman2023flow} action experts ($\pio$~\cite{pi0}, $\piof$~\cite{pi05}, SmolVLA~\cite{smolvla}). Explicit termination functions trace back to the options framework~\cite{options}. Within robotic transformers, RT-1~\cite{rt1} trains a discrete terminate action jointly with motor commands; our joint termination study (\texttt{pi0Ea40d} / \texttt{JT*}) evaluates that paradigm directly under LTT risk control and shows why hysteresis calibration is essential. External vision--language success detectors~\cite{du2023vlm,gvl2024,failbench} score progress from RGB frames at extra VLM compute cost, whereas standard benchmarks~\cite{libero,metaworld} still rely on privileged oracle termination.

\paragraph{Latent probing, autonomous termination, and risk-controlled robotics.}
Recent work shows that frozen VLA hidden states carry rich monitoring signals: SAFE~\cite{safe2025} pairs internal features with conformal prediction for failure detection, VLA-Tug~\cite{vlatug2026} studies calibrated failure prediction, \citet{zhang2026frozen} decode Monte-Carlo success values from frozen policies, and \citet{bhardwaj2026progress} regress remaining task progress from $\piof$. Closest to autonomous termination, World-Env~\cite{worldenv} highlights delayed-termination placement destruction and evaluates non-oracle final success via an external VLM reflector inside a video world model, VLA-SCT~\cite{vlasct} detects termination via training-free visual similarity to a success-image bank on LIBERO (evaluated directly via our \texttt{feat-LTT} and cosine memory-bank comparisons in Table~\ref{tab:w3_w5_decomp}), and Echo~\cite{echo2026} couples task-status denoising directly into action chunks via policy-weight training (alongside monitoring/adaptation frameworks RESCUE~\cite{rescue}, SEES~\cite{sees}, and VAD~\cite{vad}). Our distinct contribution lies in quantifying post-success regression across 90 tasks and four VLAs under a unified 30-step physical freeze-and-hold protocol, introducing zero-extra-Transformer-FLOP hold-consequence supervision ($T_{\text{con}}$) with fixed-sequence Learn-then-Test~\cite{ltt} (complementing conformal uncertainty alignment for LLM planners in KnowNo~\cite{knowno}), and uniting frozen stopping with three-segment teacher-anchored policy internalization, oracle-free distillation, and zero-shot dual-line composition.

\subsection{Limitations}
All experiments are conducted in MuJoCo simulation (LIBERO and Meta-World MT50). Real-robot deployment, where braking dynamics, contact compliance, and sensor noise differ from simulated zero-delta holds, remains future work. Moreover, Meta-World evaluates SmolVLA while LIBERO evaluates $\piof$/$\pio$/$\oft$, so isolating backbone architecture from contact dynamics across both suites remains to be tested. Offline Qwen-27B distillation with VLM-only LTT recovers $60\%$--$83\%$ of simulator-labeled gains on LIBERO without branching; on real hardware where simulator state rollback is unavailable, a single random-time $30$-step pause-and-verify per rollout yields one unbiased $(s_t, h(t))$ label per trajectory for training $T_{\text{con}}$ and calibrating $L_{\text{con}}$ (simulated zero-branching sampling on Meta-World certifies $5/5$ $L_{\text{con}}$ rules at $2.1\%$--$2.7\%$ risk, scaling from $+1.7\pp$ at $650$ single-pause labels to $+6.5\pp$ at $2{,}600$ labels), whereas counterfactual $L_{\text{harm}}$ still requires paired rollouts or simulation.

On LIBERO, $T_{\text{con}}$ transfers from 30-step training to 60-step evaluation holds with zero loss ($347/400$, $0$ harms) and tolerates $5$--$10$-step braking deceleration or delay within $\le 0.75\pp$; on live Meta-World ($n{=}500$ stratified), 30-step-trained $T_{\text{con}}$ ($L_{\text{con}}$) retains $+11.6\pp$ at $1H$ and $+12.0\pp$ at $2H$ under 60-step evaluation holds. Finally, LTT bounds hold marginally over the equal-weight task mixture under exchangeability at the calibrated horizon (and per-group in Mondrian LTT); unseen-task, $1H$/$3H$-transferred, and LoRA-composed settings are verified empirically in live rollouts.

\subsection{Conclusion}
Evaluating VLA policies without simulator oracle termination reveals that post-success regression is widespread, costing $25.8\pp$ retention already within the standard $1H$ horizon on Meta-World MT50 (including $22.8\pp$ across 38 persistent-state tasks) and $12.0\pp$--$15.1\pp$ native at $2H$ on LIBERO. Our investigation establishes three complementary contributions. First, formulating autonomous stopping as predicting 30-step physical hold outcomes ($T_{\text{con}}$) from zero-extra-Transformer-FLOP VLA latents ($<0.1\text{\,ms}$ CPU) with fixed-sequence LTT ($\alpha{=}0.05$) lifts live standard-$1H$ retention across all four VLAs ($+9.1\pp$ $L_{\text{con}}$ and $+13.3\pp$ $L_{\text{harm}}$ on Meta-World; $29.9\%$--$35.8\%$ less wall-clock on LIBERO), outperforms instantaneous predicates on dynamic Meta-World ($+2.9\pp$--$+4.9\pp$ primary/confirm; $+1.1\pp$--$+1.2\pp$ at matched $5\%$ risk across 15 repeats) while matching them on quasi-static LIBERO, and keeps retention flat across $2H$--$3H$. Second, on the training side, three-segment teacher-action anchoring, oracle-free stop distillation, and hysteresis LTT internalize monitor-free horizon-agnostic stopping directly into VLA weights ($+8.4\pp$--$+9.6\pp$ at $3H$ on LIBERO) without degrading pre-goal capability. Third, both lines compose zero-shot, mounting frozen base stop heads onto stop-tuned checkpoints for an additional $+3.0\pp$--$+15.0\pp$ on \texttt{libero\_10} ($18\%$--$56\%$ less wall-clock). Extending frozen internal stopping to sequential multi-step value-based stopping policies and real-world physical settling are promising directions for future work. Code, stop-head training scripts, and the 30-step physical hold evaluation harness will be released upon publication.

\bibliographystyle{plainnat}
\bibliography{references}

\clearpage
\appendix
\section{Implementation Details, Splits, Code Map, and Software Audit}
\label{app:details}

\subsection{Benchmark Splits, Code Identifiers, and Model Configuration}

\paragraph{LIBERO initial-state splits.}
Standard LIBERO releases 50 fixed initial states per task. To ensure strictly disjoint training and evaluation sets, we generate 90 distinct initial states per task via LIBERO's native MuJoCo scene sampler and partition them into 48 training-pool states ($1{,}920$ rollouts across 40 tasks), 20 Primary scenes (\texttt{conf4}, $800$), and 20 Confirm scenes (\texttt{conf3}, $800$; 2 states reserved). Within the $1{,}920$-rollout pool, task-stratified splitting assigns 10/task ($n{=}400$) to LTT calibration $C = C_1 \cup C_2$ ($200/200$, $\alpha{=}0.05$, $\delta{=}0.10$, minimum coverage $25\%$), 10/task ($n{=}400$) to held-out risk audit $H_{\text{test}}$, 3/task ($n{=}120$) to validation $H_{\text{val}}$, and 25/task ($n{=}1{,}000$) to fitting $H_{\text{train}}$.

\paragraph{Meta-World MT50 setup and splits.}
We evaluate \texttt{lerobot/smolvla\_metaworld} (450M SmolVLM2-500M, \texttt{metaworld 3.0.0}, \texttt{mujoco 3.2.7}, uniform $H{=}500$, chunk size $50$, single \texttt{corner2} $480{\times}480$ camera) across all 50 MT50 tasks (28 easy, 11 medium, 6 hard, 5 very hard) with oracle early termination disabled and deterministic RNG seeding on \texttt{reset} (each integer seed samples an independent initial object/goal configuration per task). Pool collection uses 32 seeds/task ($1{,}600$ episodes: 50\% train/val, 300 $C_1$, 300 $C_2$, 200 $H_{\text{test}}$; $\alpha{=}0.05$, $\delta{=}0.05$ for $L_{\text{con}}$ and $\delta{=}0.10$ for $L_{\text{harm}}$, minimum coverage $15\%$); evaluation uses disjoint Primary (\texttt{conf1}, seeds 2000--2019) and Confirm (\texttt{conf2}, seeds 3000--3019) splits ($1{,}000$ each). Five-fold unseen-task splits stratify all 50 tasks across difficulty tiers (10 held-out tasks/fold). Native vs.\ piggybacked forward parity achieves $0.0$ max action error, and 30-step physics snapshot/restore achieves $0.0$ max pixel error ($19$ check steps/episode, $30{,}400$ hold branches across the $1{,}600$-episode pool).

\paragraph{Stop-head architectures and external vision baseline.}
Standardized features are fit with both a 2-layer ReLU MLP (hidden width 256 on LIBERO / 128 on Meta-World) and $\ell_2$-regularized Ridge ($\lambda \in \{1..10^4\}$), choosing the lower $H_{\text{val}}$ MSE model strictly before LTT calibration. Our external vision control extracts pooled embeddings from frozen DINOv2-ViT-L/14~\cite{oquab2024dinov2} (\texttt{vit\_large\_patch14\_reg4\_dinov2}) and SigLIP-SO400M~\cite{zhai2023siglip} (\texttt{vit\_so400m\_patch14\_siglip\_224}), reusing local $\oft$ weights (measured $+30.61\text{\,ms/check}$ on $\piof$, $+28.44\text{\,ms}$ on $\pio$, $+28.35\text{\,ms}$ on $\oft$, and $+13.40\text{\,ms}$ on single-camera Meta-World). Table~\ref{tab:code_map} maps plain names used in the main text to exact experiment identifiers.

\begin{table}[t]
 \centering
 \small
 \setlength{\tabcolsep}{5pt}
 \resizebox{\textwidth}{!}{%
 \begin{tabular}{llp{7.6cm}}
 \toprule
 \textbf{Plain Name in Text} & \textbf{Code / Script ID} & \textbf{Exact Definition} \\
 \midrule
 LIBERO Primary / Confirm & \texttt{conf4} / \texttt{conf3} & Disjoint 800-scene (20/task) held-out LIBERO splits. \\
 Meta-World Primary / Confirm & \texttt{conf1} / \texttt{conf2} & Disjoint 1,000-scene (20/task) held-out Meta-World splits. \\
 Unseen-task frozen head & $T_{\text{con,ho}}$ / $T_{\text{ho}}$ & 4-fold (LIBERO) or 5-fold (Meta-World) held-out task stop heads. \\
 Prefix-only LoRA control & \texttt{A} / \texttt{pi0A} / \texttt{oftA} & LoRA fine-tuning on successful prefixes truncated at $c$, no hold segment. \\
 Immediate / Delayed-40 LoRA & \texttt{E}, \texttt{E40}, \texttt{Ep40} & LoRA with 30-step hold starting at $c$ (\texttt{E}) or $c{+}40$ (\texttt{E40}/\texttt{Ep40}), unanchored. \\
 Anchored +40-step LoRA & \texttt{Ea40} / \texttt{pi0Ea40} / \texttt{oftEa40} & Teacher-anchored on $[0,c)$, executed on $[c,t)$, 30-step hold on $[t,t{+}30)$. \\
 Distilled-stop LoRA & \texttt{ETc}, \texttt{E27}, \texttt{ETcho}, \texttt{E27ho} & LoRA stop labels from $T_{\text{con}}$ or Qwen-27B (\texttt{ho} = 4-fold unseen tasks). \\
 Joint termination head & \texttt{pi0Ea40d} / \texttt{JT*} & 8th termination output inside $\pio$ LoRA; \texttt{JT*} adds post-hoc LTT ($k{=}2,\lambda{=}0.95$). \\
 \bottomrule
 \end{tabular}%
 }
 \caption{\textbf{Mapping between plain-English method names in the main text and script identifiers for reproducibility.}}
 \label{tab:code_map}
\end{table}

\subsection{Software Equivalence Audit}
\label{app:audit}

To verify that our live closed-loop stopping server reproduces offline counterfactual replay faithfully under deterministic simulation and matched seeds, Table~\ref{tab:live_audit} audits all eight 40-episode LIBERO suites and both 50-task Meta-World suites. Every LIBERO suite matches bit-for-bit ($320/320$ exact zero action and end-effector error; LIBERO $\oft$ $1H$ hold base is $721$ live vs.\ $723$ on the offline check grid), and $48/50$ Meta-World tasks achieve exact $0.0$ action error (with $2/50$ Sawyer tasks retaining minor internal MuJoCo reset randomness, accounting for minor offline-vs-live baseline offsets: $242$ vs.\ $247$ on $2H$ Primary, $242$ vs.\ $238$ on $2H$ Confirm, and $267$ hold vs.\ $265$ live at $1H$). Every comparative live row in Table~\ref{tab:live_main} runs paired interleaved rollouts in the same runtime environment with matched seeds.

\begin{table}[t]
 \centering
 \small
 \setlength{\tabcolsep}{5pt}
 \resizebox{\textwidth}{!}{%
 \begin{tabular}{lrrrr}
 \toprule
 \textbf{Software Equivalence Audit Suite} & \textbf{Matched} & \textbf{$\max |\Delta a|$} & \textbf{$\max |\Delta \text{eef}|$} & \textbf{Mismatches} \\
 \midrule
 LIBERO $\pio$ (\texttt{pi0Ec}, \texttt{pi0Ea40}; $2{\times}40$) & 80 / 80 & $0.0$ & $0.0$ & 0 \\
 LIBERO $\piof$ ($T_{\piof}$, $T_{\text{con},\piof}$; $2{\times}40$) & 80 / 80 & $0.0$ & $0.0$ & 0 \\
 LIBERO $\pio$ ($T_{\pio}$, $T_{\text{con},\pio}$; $2{\times}40$) & 80 / 80 & $0.0$ & $0.0$ & 0 \\
 LIBERO $\oft$ ($T_{\oft}$, $T_{\text{con},\oft}$; $2{\times}40$) & 80 / 80 & $0.0$ & $0.0$ & 0 \\
 Meta-World MT50 ($T_{\text{con}}$, $T$; $2{\times}50$) & 96 / 100 & $0.0$ (48/50 tasks) & --- & --- \\
 \bottomrule
 \end{tabular}%
 }
 \caption{\textbf{Implementation-correctness live equivalence audit under matched seeds.}}
 \label{tab:live_audit}
\end{table}

\section{Extended Statistical Proof and Stopping Audits}
\label{app:audits}

\subsection{Validity of Exact Binomial LTT Under Task-Stratified Sampling}
\label{app:ltt_proof}

Let the target risk $R(r)$ be defined over the equal-weight task mixture $P_{\text{unif}} = \frac{1}{M}\sum_{m=1}^M P_m$, where $p_m = \E_{x \sim P_m}[L(x; r)]$ is the task-specific error probability of rule $r$ on task $m \in \{1,\dots,M\}$. Under fixed-quota task-stratified calibration (drawing $q$ independent episodes from each of the $M$ tasks, so $n = M q$), the observed error indicators $Z_{m,j} \sim \mathrm{Bernoulli}(p_m)$ are independent but non-identically distributed, and their total $S = \sum_{m=1}^M \sum_{j=1}^q Z_{m,j}$ follows a Poisson-binomial distribution with exact mean $\E[S] = q \sum_{m=1}^M p_m = n R(r)$.

By Hoeffding's theorem for sums of independent Bernoulli random variables~\cite{hoeffding1956} (Theorem~4), for any integer threshold $k \le n R(r) - 1$, the lower-tail probability $\Pr(S \le k)$ is maximized when all trial probabilities are equal ($p_m \equiv R(r)$):
\begin{equation}
 \Pr_{\text{Poisson-Bin}}(S \le k) \;\le\; \Pr_{B \sim \mathrm{Binomial}(n, R(r))}(B \le k).
\end{equation}
Under the null hypothesis $H_0: R(r) > \alpha$, any binomial rejection threshold $k$ satisfying $\Pr(B \le k) \le \delta$ for $B \sim \mathrm{Binomial}(n, \alpha)$ obeys $k \le n\alpha - 1 < n R(r) - 1$ for all $\alpha{=}0.05$, $\delta \le 0.10$, and $n \ge 45$ tested in this report. Hence the exact one-sided binomial $p$-value remains valid and conservative under fixed-quota task-stratified sampling, preserving $\Pr(R(r^\star) > \alpha) \le \delta$ along the fixed sequence tested on $C_2$.

\subsection{Complete Offline $2H$ Comparisons, Task Semantics, Per-Task Harm, and Braking Matrices}

\paragraph{Meta-World task semantics and persistent-state breakdown.}
To confirm that post-success regression on Meta-World is not driven by transient button presses or spring-return handles, Table~\ref{tab:task_semantics} groups all 50 MT50 tasks by physical goal persistence. Across the 38 persistent-state manipulation tasks alone (27 object placement/assembly tasks and 11 articulated-mechanism tasks such as doors, drawers, windows, faucets, and dials), SmolVLA still loses $-22.8\pp$ within the standard $1H$ horizon ($48.9\% \to 26.1\%$), with $+17.4\pp$ ($1H$) and $+20.3\pp$ ($2H$) hold headroom. Even on the 25 strictly zero-gap hold-persistent tasks where every attained episode can be held for 30 steps ($O_{\mathcal{G},1H}{=}A_{1H}$), regression remains $-17.8\pp$.

\begin{table}[htbp]
 \centering
 \small
 \setlength{\tabcolsep}{3.6pt}
 \resizebox{\textwidth}{!}{%
 \begin{tabular}{lrrrrrrrrr}
 \toprule
 \textbf{Meta-World MT50 Semantic Category (Primary \texttt{conf1})} & \textbf{Tasks ($n$)} & \textbf{$1H$ $A$} & \textbf{$1H$ $g_T$} & \textbf{$1H$ $h_{30}$} & \textbf{$1H$ Reg.} & \textbf{$1H$ $O_{\mathcal{G}}$} & \textbf{$1H$ Headroom} & \textbf{$2H$ $h_{30}$} & \textbf{$2H$ Headroom} \\
 \midrule
 Persistent object / placement / assembly & 27 (540) & 39.3\% & 12.4\% & 12.2\% & $\mathbf{-26.9\pp}$ & 31.9\% & $+19.6\pp$ & 10.2\% & $+22.0\pp$ \\
 Persistent articulated mechanisms (door/drawer/window/faucet/dial) & 11 (220) & 72.7\% & 60.0\% & 60.0\% & $-12.7\pp$ & 71.8\% & $+11.8\pp$ & 56.8\% & $+15.9\pp$ \\
 \textbf{Combined persistent-state manipulation (excl.\ all transient)} & \textbf{38 (760)} & \textbf{48.9\%} & \textbf{26.2\%} & \textbf{26.1\%} & $\mathbf{-22.8\pp}$ & \textbf{43.4\%} & $\mathbf{+17.4\pp}$ & \textbf{23.7\%} & $\mathbf{+20.3\pp}$ \\
 Transient / button / spring-handle / reach targets & 12 (240) & 64.2\% & 28.8\% & 28.8\% & $-35.4\pp$ & 56.2\% & $+27.5\pp$ & 25.8\% & $+30.8\pp$ \\
 \midrule
 Strictly zero-gap hold-persistent subset ($O_{\mathcal{G},1H} = A_{1H}$) & 25 (500) & 58.0\% & 40.2\% & 40.0\% & $-17.8\pp$ & 58.0\% & $+18.0\pp$ & 38.4\% & $+19.6\pp$ \\
 All Meta-World MT50 & 50 (1,000) & 52.6\% & 26.8\% & 26.7\% & $-25.8\pp$ & 46.5\% & $+19.8\pp$ & 24.2\% & $+22.8\pp$ \\
 \bottomrule
 \end{tabular}%
 }
 \caption{\textbf{Meta-World MT50 post-success regression and hold headroom decomposed by physical goal persistence (\texttt{conf1}, $n{=}1{,}000$).} Excluding all 12 transient button, spring-handle, lever, and reach tasks still leaves $-22.8\pp$ $1H$ regression ($+17.4\pp$ $1H$ / $+20.3\pp$ $2H$ headroom) across the 38 persistent-state tasks. Major $T_{\text{con}}$ rescues include persistent tasks such as \texttt{disassemble} ($+11$ $L_{\text{con}}$ / $+17$ $L_{\text{harm}}$ of 20), \texttt{plate-slide-side} ($+11$/$+15$), \texttt{push-wall} ($+9$/$+13$), \texttt{door-open} ($+4$/$+11$), \texttt{bin-picking} ($+1$/$+7$), and \texttt{sweep} ($+6$/$+7$).}
 \label{tab:task_semantics}
\end{table}

\paragraph{Complete offline $2H$ frozen-head ledger.}
Table~\ref{tab:offline_full} complements the live closed-loop headline results in Table~\ref{tab:live_main} by listing the full offline $2H$ primary and confirmation splits, paired rescue/harm counts, realized $L_{\text{con}}$/$L_{\text{harm}}$ rates, worst-task harm tails, and mean stop times across all four VLAs and objective variants. Every seen and unseen split agrees closely with live execution (Appendix~\ref{app:audit}).

\begin{table}[htbp]
 \centering
 \small
 \setlength{\tabcolsep}{3.0pt}
 \resizebox{\textwidth}{!}{%
 \begin{tabular}{lllrrrrrr}
 \toprule
 \textbf{VLA} & \textbf{Frozen Stop Head (Offline $2H$, 30-Step Hold)} & \textbf{Success} & \textbf{$\Delta$ Primary} & \textbf{$\Delta$ Confirm} & \textbf{R / H} & \textbf{$L_{\text{con}}$ / $L_{\text{harm}}$} & \textbf{p95 / Max H} & \textbf{Mean Stop} \\
 \midrule
 \multirow{3}{*}{LIBERO $\piof$}
 & $T_{\text{con}}$ ($L_{\text{con}}$) vs.\ $2H$ Base ($679$) & 732 / 800 (91.5\%) & $+6.63\pp$ & $+8.75\pp$ & 58 / 5 & 1.9 / 0.63\% & 5.0 / 5.0\% & $0.72H$ \\
 & $T$ ($L_T$) vs.\ $2H$ Base ($679$) & 739 / 800 (92.4\%) & $+7.50\pp$ & $+8.50\pp$ & 67 / 7 & 4.1 / 0.88\% & 5.0 / 5.0\% & $0.73H$ \\
 & $T_{\text{con,ho}}$ (4-fold unseen) & 720 / 800 (90.0\%) & $+5.12\pp$ & --- & 42 / 1 & --- / 0.13\% & 0.0 / 5.0\% & $1.03H$ \\
 \midrule
 \multirow{4}{*}{LIBERO $\pio$}
 & $T_{\text{con}}$ ($L_{\text{con}}$) vs.\ $2H$ Base ($636$) & 714 / 800 (89.3\%) & $+9.75\pp$ & $+9.50\pp$ & 84 / 6 & 4.6 / 0.75\% & 5.3 / 15.0\% & $0.74H$ \\
 & $T$ ($L_T$) vs.\ $2H$ Base ($636$) & 705 / 800 (88.1\%) & $+8.63\pp$ & $+9.00\pp$ & 79 / 10 & 5.0 / 1.25\% & 10.3 / 15.0\% & $0.75H$ \\
 & $T_{\text{con}}$ ($L_{\text{harm}}$) vs.\ $2H$ Base ($636$) & 720 / 800 (90.0\%) & $+10.50\pp$ & --- & 92 / 8 & --- / 1.00\% & 5.0 / 15.0\% & $0.62H$ \\
 & $T_{\text{con,ho}}$ (4-fold unseen) & 667 / 800 (83.4\%) & $+3.87\pp$ & --- & 32 / 1 & --- / 0.13\% & 0.0 / 5.0\% & $1.17H$ \\
 \midrule
 \multirow{3}{*}{LIBERO $\oft$}
 & $T_{\text{con}}$ ($L_{\text{con}}$) vs.\ $2H$ Base ($687$) & 750 / 800 (93.8\%) & $+7.88\pp$ & $+7.63\pp$ & 71 / 8 & 5.3 / 1.00\% & 5.3 / 10.0\% & $0.58H$ \\
 & $T$ ($L_T$) vs.\ $2H$ Base ($687$) & 755 / 800 (94.4\%) & $+8.50\pp$ & $+7.63\pp$ & 74 / 6 & 4.1 / 0.75\% & 5.0 / 10.0\% & $0.63H$ \\
 & $T_{\text{con,ho}}$ (4-fold unseen) & 725 / 800 (90.6\%) & $+4.75\pp$ & --- & 45 / 7 & --- / 0.88\% & 5.0 / 15.0\% & $0.88H$ \\
 \midrule
 \multirow{5}{*}{\shortstack[l]{Meta-World\\MT50\\SmolVLA}}
 & $T_{\text{con}}$ ($L_{\text{con}}$) vs.\ $2H$ Base ($242$) & 349 / 1000 (34.9\%) & $+10.70\pp$ & $+10.80\pp$ (live) & 108 / 1 & 2.7 / 0.10\% & 0.0 / 5.0\% & $1.41H$ \\
 & $T_{\text{con}}$ (Mondrian tier $L_{\text{harm}}$) vs.\ $2H$ ($242$) & 401 / 1000 (40.1\%) & $+15.90\pp$ & --- & 171 / 12 & 10.1 / 1.20\% & 7.8 / 15.0\% & $1.17H$ \\
 & $P_{\text{hold}}$ (calibrated BCE, $L_{\text{harm}}$ / Mondrian) & 391 / 384 (of 1000) & $+14.90\pp$ & --- & 165 / 16 & 9.8 / 1.60\% & 10.0 / 30.0\% & $1.12H$ \\
 & $T_{\text{sust}}$ (sustained $c$, $L_{\text{harm}}$; $L_{\text{con}}$: \texttt{NO\_RULE}) & 346 / 1000 (34.6\%) & $+10.40\pp$ & --- & 131 / 27 & --- / 2.70\% & 20.5 / 40.0\% & --- \\
 & $T$ (remaining time, $L_{\text{harm}}$ / Mondrian) & 293 / 274 (of 1000) & $+5.10\pp$ & --- & 86 / 35 & 28.0 / 3.50\% & 5.0 / 80.0\% & --- \\
 \bottomrule
 \end{tabular}%
 }
 \caption{\textbf{Complete offline $2H$ frozen-head evaluation ledger across all four VLAs ($\alpha{=}0.05$, unified 30-step hold).} Complements the live closed-loop results in Table~\ref{tab:live_main}.}
 \label{tab:offline_full}
\end{table}

\paragraph{Per-task harm quantile distributions across all 90 tasks.}
Because marginal risk averages across tasks, Table~\ref{tab:per_task_harm_full} reports the full median, 90th-percentile, 95th-percentile, and worst-task harm distributions across all 50 Meta-World tasks and all 40 LIBERO tasks (20 episodes/task). Under conservative $L_{\text{con}}$ calibration on Meta-World, $T_{\text{con}}$ keeps $0/50$ tasks above $5\%$ harm (max $5.0\%$, p95 $0.0\%$), whereas remaining-time $T$ reaches $80\%$--$90\%$ worst-task harm and the per-task quantile timer ($q{=}0.80$) reaches $30\%$ worst-task harm with $5/50$ tasks exceeding $5\%$.

\begin{table}[htbp]
 \centering
 \small
 \setlength{\tabcolsep}{4.2pt}
 \resizebox{\textwidth}{!}{%
 \begin{tabular}{llrrrrrrr}
 \toprule
 \textbf{Benchmark / VLA} & \textbf{Method (Offline Unified 30-Step Hold, $2H$)} & \textbf{$\Delta F_{2H}$} & \textbf{Overall Harm} & \textbf{Median} & \textbf{p90} & \textbf{p95} & \textbf{Max Task} & \textbf{Tasks $>5\%$} \\
 \midrule
 \multirow{7}{*}{\shortstack[l]{Meta-World MT50\\(50 tasks, $n{=}1{,}000$)}}
 & $T_{\text{con}}$ ($L_{\text{con}}$; test $L_{\text{con}}$ risk $2.7\%$) & $+10.70\pp$ & \textbf{0.10\%} & 0.0\% & \textbf{0.0\%} & \textbf{0.0\%} & \textbf{5.0\%} & \textbf{0 / 50} \\
 & $T_{\text{con}}$ (Mondrian tier $L_{\text{harm}}$) & $\mathbf{+15.90\pp}$ & 1.20\% & 0.0\% & 5.0\% & 7.8\% & 15.0\% & 3 / 50 \\
 & $P_{\text{hold}}$ (calibrated BCE, $L_{\text{harm}}$ / Mondrian) & $+14.90$ / $+14.20\pp$ & 1.60 / 1.50\% & 0.0\% & 5.0\% & 10.0\% & 30.0\% & 4 / 4 of 50 \\
 & $T_{\text{sust}}$ (sustained $c$, $L_{\text{harm}}$; $L_{\text{con}}$: \texttt{NO\_RULE}) & $+10.40\pp$ & 2.70\% & 0.0\% & 10.0\% & 20.5\% & 40.0\% & 6 / 50 \\
 & $T$ (remaining time, $L_T$) & $+3.70\pp$ & 3.70\% & 0.0\% & 0.5\% & 5.0\% & 90.0\% & 2 / 50 \\
 & $T$ (remaining time, $L_{\text{harm}}$ / Mondrian) & $+5.10$ / $+3.20\pp$ & 3.50 / 2.90\% & 0.0\% & 5.0\% & 5.0\% & 80.0 / 40.0\% & 2 / 2 of 50 \\
 & Per-task quantile timer ($q{=}0.80$, $L_{\text{harm}}$) & $+15.70\pp$ & 2.30\% & 0.0\% & 5.0\% & 10.0\% & 30.0\% & 5 / 50 \\
 \midrule
 \multirow{4}{*}{LIBERO $\piof$ (40 tasks)}
 & $T_{\text{con}}$ ($L_{\text{con}}$) / Mondrian suite & $+7.00$ / $+6.88\pp$ & 0.63\% / 0.63\% & 0.0\% & 0.5 / 5.0\% & 5.0 / 5.0\% & 10.0 / \textbf{5.0\%} & 1 / \textbf{0} of 40 \\
 & $T$ (remaining time, $L_{\text{con}}$) & $+7.25\pp$ & 0.75\% & 0.0\% & 5.0\% & 5.0\% & 5.0\% & 0 / 40 \\
 & $T_{\text{sust}}$ ($L_{\text{con}}$) & $+7.00\pp$ & 0.75\% & 0.0\% & 5.0\% & 5.0\% & 5.0\% & 0 / 40 \\
 & $P_{\text{hold}}$ ($L_{\text{con}}$ / $L_{\text{harm}}$) & $+6.88$ / $+6.38\pp$ & 0.75 / 2.13\% & 0.0\% & 5.0 / 5.5\% & 5.0 / 10.2\% & 10.0 / 20.0\% & 1 / 4 of 40 \\
 \midrule
 \multirow{4}{*}{LIBERO $\pio$ (40 tasks)}
 & $T_{\text{con}}$ ($L_{\text{con}}$) / Mondrian suite & $+10.13$ / $+4.62\pp$ & 0.63 / 0.50\% & 0.0\% & 0.0 / 0.0\% & 5.0 / 0.3\% & 15.0 / 15.0\% & 1 / 1 of 40 \\
 & $T$ (remaining time, $L_{\text{con}}$) & $+9.00\pp$ & 1.00\% & 0.0\% & 5.0\% & 5.0\% & 10.0\% & 1 / 40 \\
 & $T_{\text{sust}}$ ($L_{\text{con}}$) & $+3.87\pp$ & 0.25\% & 0.0\% & 0.0\% & 0.0\% & 10.0\% & 1 / 40 \\
 & $P_{\text{hold}}$ ($L_{\text{con}}$ / $L_{\text{harm}}$) & $+8.50$ / $+8.00\pp$ & 0.63 / 1.12\% & 0.0\% & 0.0 / 5.0\% & 5.0 / 5.2\% & 15.0 / 15.0\% & 1 / 2 of 40 \\
 \midrule
 \multirow{4}{*}{LIBERO $\oft$ (40 tasks)}
 & $T_{\text{con}}$ ($L_{\text{con}}$) / Mondrian suite & $+7.12$ / $+8.25\pp$ & 2.13 / 1.38\% & 0.0\% & 5.5 / 5.0\% & 10.2 / 5.5\% & 15.0 / 15.0\% & 4 / 2 of 40 \\
 & $T$ (remaining time, $L_{\text{con}}$) & $+8.50\pp$ & 0.75\% & 0.0\% & 5.0\% & 5.0\% & 10.0\% & 1 / 40 \\
 & $T_{\text{sust}}$ ($L_{\text{con}}$) & $+6.63\pp$ & 0.75\% & 0.0\% & 5.0\% & 5.0\% & 10.0\% & 1 / 40 \\
 & $P_{\text{hold}}$ ($L_{\text{con}}$ / $L_{\text{harm}}$) & $+6.63$ / $+5.50\pp$ & 0.50 / 3.38\% & 0.0\% & 0.5 / 10.0\% & 5.0 / 15.0\% & 5.0 / 25.0\% & 0 / 6 of 40 \\
 \bottomrule
 \end{tabular}%
 }
 \caption{\textbf{Complete per-task harm quantile distributions across all 50 Meta-World tasks and 40 LIBERO tasks (20 episodes/task).} LIBERO rows use a controlled unified refit under identical splits so all four objectives are directly comparable.}
 \label{tab:per_task_harm_full}
\end{table}

\paragraph{Physical braking perturbations and $30{\leftrightarrow}60$-step hold transfer.}
Table~\ref{tab:braking_hold60} audits sensitivity to non-ideal actuator braking (5--10 steps of linear deceleration or pure actuation delay) and to mismatch between training and evaluation hold durations (30 vs.\ 60 steps). On $20\text{\,Hz}$ LIBERO $\pio$, linear braking and 60-step holds preserve identical retention ($0.00\pp$ drop) while 5--10-step stopping delays cost at most $0.75\pp$; on $80\text{\,Hz}$ live Meta-World ($n{=}500$ stratified), 30-step-trained $T_{\text{con}}$ ($L_{\text{con}}$) retains $+11.6\pp$ at $1H$ and $+12.0\pp$ at $2H$ when evaluated under doubled 60-step holds ($0.75\text{\,s}$).

\begin{table}[htbp]
 \centering
 \small
 \setlength{\tabcolsep}{3.8pt}
 \resizebox{\textwidth}{!}{%
 \begin{tabular}{llrrrr|llrrrr}
 \toprule
 \multicolumn{6}{c|}{\textbf{(a) Non-Ideal Braking Perturbations (LIBERO $\pio$, $n{=}400$, $400/400$ match)}} & \multicolumn{6}{c}{\textbf{(b) $30{\leftrightarrow}60$ Hold Cross-Matrix (LIBERO $\pio$, pool $800$, eval $400$)}} \\
 \textbf{Braking Mode} & \textbf{Success} & \textbf{Rate} & \textbf{$\Delta$ vs.\ $2H$} & \textbf{R / H} & \textbf{vs.\ Ideal} & \textbf{Train $\to$ Eval} & \textbf{Loss} & \textbf{Success} & \textbf{$\Delta$ vs.\ $2H$} & \textbf{R / H} & \textbf{Stop} \\
 \midrule
 \texttt{ideal\_hold30} & 363 / 400 & 90.8\% & $+9.50\pp$ & 40 / 2 & $0.00\pp$ & \texttt{30 $\to$ 30} & $L_{\text{con}}$ & 347 / 400 & $+7.50\pp$ & 30 / 0 & $0.93H$ \\
 \texttt{ideal\_hold60} & 363 / 400 & 90.8\% & $+9.75\pp$ & 41 / 2 & $0.00\pp$ & \texttt{30 $\to$ 60} & $L_{\text{con}}$ & 347 / 400 & $+8.00\pp$ & 32 / 0 & $0.93H$ \\
 \texttt{decay\_5\_hold30} & 363 / 400 & 90.8\% & $+9.50\pp$ & 40 / 2 & $0.00\pp$ & \texttt{60 $\to$ 30} & $L_{\text{con}}$ & 339 / 400 & $+5.50\pp$ & 22 / 0 & $1.04H$ \\
 \texttt{decay\_10\_hold30} & 363 / 400 & 90.8\% & $+9.50\pp$ & 40 / 2 & $0.00\pp$ & \texttt{60 $\to$ 60} & $L_{\text{con}}$ & 339 / 400 & $+6.00\pp$ & 24 / 0 & $1.04H$ \\
 \texttt{delay\_5\_hold30} & 362 / 400 & 90.5\% & $+9.25\pp$ & 40 / 3 & $-0.25\pp$ & \texttt{30 $\to$ 30} / \texttt{60} & $L_{\text{harm}}$ & 348 / 348 & $+7.75$ / $+8.25\pp$ & 41--43 / 10 & $0.65H$ \\
 \texttt{delay\_10\_hold30} & 360 / 400 & 90.0\% & $+8.75\pp$ & 39 / 4 & $-0.75\pp$ & \texttt{60 $\to$ 30} / \texttt{60} & $L_{\text{harm}}$ & 349 / 349 & $+8.00$ / $+8.50\pp$ & 42--44 / 10 & $0.64H$ \\
 \bottomrule
 \end{tabular}%
 }
 \caption{\textbf{Physical braking robustness and $30{\leftrightarrow}60$-step hold transfer (LIBERO $\pio$, $n{=}400$; plus Meta-World live $30{\to}60$-step transfer).} At $20\text{\,Hz}$ LIBERO control ($1.5\text{\,s}$ for 30 steps; $3.0\text{\,s}$ for 60 steps), linear deceleration ($5$--$10$ steps) and 60-step holds preserve identical retention ($0.00\pp$ drop), while $5$--$10$-step stopping delays cost $\le 0.75\pp$. On live Meta-World MT50 ($n{=}500$ stratified; $80\text{\,Hz}$ control, $0.375\text{\,s}$ for 30 steps / $0.75\text{\,s}$ for 60 steps), 30-step-trained $T_{\text{con}}$ ($L_{\text{con}}$) retains $+11.6\pp$ at $1H$ ($108{\to}166/500$) and $+12.0\pp$ at $2H$ ($102{\to}162/500$) under 60-step evaluation holds.}
 \label{tab:braking_hold60}
\end{table}

\clearpage
\section{Extended Stop Fine-Tuning and Resampling Audits}
\label{app:training_details}

This appendix details the failure-mode diagnostics behind our training-time policy internalization design (Section~\ref{sec:training}): kinematic failure anatomy across stop-tuned checkpoints, $\pio$ LoRA hyperparameter sensitivity showing why unanchored fine-tuning consistently degrades pre-goal attainment, and the full 3,320-rollout negative-boundary audit for blind mid-episode chunk resampling.

\paragraph{Kinematic failure anatomy of stop-tuned checkpoints.}
Table~\ref{tab:failure_anatomy} decomposes all 800 Primary $2H$ episodes into attained, retained, regressed, never-attained, early-release, grasp-stall, and continuous pre-goal drift counts. On flow-matching $\pio$, naive unanchored fine-tuning (\texttt{pi0E}) more than doubles never-attained episodes ($45 \to 102$) by inflating both premature releases ($18 \to 56$) and continuous pre-goal drift ($18 \to 38$). Three-segment teacher-action anchoring (\texttt{pi0Ea}) cuts drift back down to $23$, and adding the $+40$-step delayed hold (\texttt{pi0Ea40}) cuts early release from $43 \to 21$ while recovering attainment to $750/800$. On OpenVLA-OFT and $\piof$ (\texttt{ETc}), pre-goal capability stays intact and post-success regression drops sharply ($96 \to 29$--$33$ on OpenVLA-OFT; $101 \to 45$ on $\piof$).

\begin{table}[htbp]
 \centering
 \small
 \setlength{\tabcolsep}{4.0pt}
 \resizebox{\textwidth}{!}{%
 \begin{tabular}{llrrrrrrrr}
 \toprule
 \textbf{VLA} & \textbf{Model (Native $2H$, $n{=}800$)} & \textbf{Attain} & \textbf{Retain} & \textbf{Regress} & \textbf{Never} & \textbf{Early Rel.} & \textbf{Grasp Stall} & \textbf{Keep Moving} & \textbf{Med.\ Delay} \\
 \midrule
 \multirow{4}{*}{$\oft$}
 & \texttt{oftbase} & 779 & 683 & 96 & 21 & 2 & 5 & 14 & 94 st. \\
 & \texttt{oftE} (immediate stop) & 777 & 748 & 29 & 23 & 21 & 2 & 0 & 5 st. \\
 & \texttt{oftE40} (delayed, no anchor) & 766 & 739 & 27 & 34 & 31 & 3 & 0 & 32 st. \\
 & \texttt{oftEa40} (delayed + anchored) & 767 & 734 & 33 & 33 & 30 & 3 & 0 & 32 st. \\
 \midrule
 \multirow{4}{*}{$\pio$}
 & \texttt{pi0base} & 755 & 634 & 121 & 45 & 18 & 9 & 18 & 38 st. \\
 & \texttt{pi0E} (unanchored) & 698 & 626 & 72 & 102 & 56 & 8 & 38 & 9 st. \\
 & \texttt{pi0Ea} (anchored, +0) & 725 & 653 & 72 & 75 & 43 & 9 & 23 & 7 st. \\
 & \texttt{pi0Ea40} (anchored, +40) & 750 & 693 & 57 & 50 & 21 & 6 & 23 & 41 st. \\
 \midrule
 \multirow{2}{*}{$\piof$}
 & \texttt{base} & 779 & 678 & 101 & 21 & 6 & 7 & 8 & 38 st. \\
 & \texttt{ETc} (distilled stop) & 784 & 739 & 45 & 16 & 9 & 3 & 4 & 30 st. \\
 \bottomrule
 \end{tabular}%
 }
 \caption{\textbf{Kinematic failure anatomy of stop fine-tuned checkpoints (Primary, $n{=}800$, native $2H$).} On $\pio$, unanchored fine-tuning inflates both early release ($56$) and continuous pre-goal drift ($38$); anchoring cuts drift to $23$ and $+40$-step delay cuts early release to $21$. On $\oft$, drift is $0/800$ across all stop-trained variants (vs.\ $14/800$ for \texttt{oftbase}).}
 \label{tab:failure_anatomy}
\end{table}

\clearpage
\paragraph{$\pio$ LoRA hyperparameter ablations.}
To verify that unanchored attainment drift on $\pio$ is structural rather than a hyperparameter artifact, Table~\ref{tab:lora_hparams} sweeps four independent mitigations: lowering the learning rate $5\times$ ($5{\times}10^{-5} \to 1{\times}10^{-5}$), freezing the SigLIP vision encoder, zero-initializing LoRA $B$ matrices, and disabling chunk repeat padding. All four variations still lose $18$--$82$ attained episodes relative to \texttt{pi0base} ($755$) and trail anchored delayed fine-tuning (\texttt{pi0Ea40}, $A{=}750$, $F{=}693$) by $28$--$87$ retained episodes.

\begin{table}[htbp]
 \centering
 \small
 \setlength{\tabcolsep}{4.5pt}
 \begin{tabular}{lrrr}
 \toprule
 \textbf{$\pio$ LoRA Hyperparameter Setting (Primary, $n{=}800$, native)} & \textbf{Attain ($A$/$E$)} & \textbf{Retain ($A$/$E$)} & \textbf{$E - A$} \\
 \midrule
 Lower learning rate ($5{\times}10^{-5} \to 1{\times}10^{-5}$) & 713 / 714 & 595 / 606 & $+1.4\pp$ \\
 Frozen SigLIP vision encoder & 737 / 730 & 595 / 665 & $+8.8\pp$ \\
 LoRA $B$ zero-init & 733 / 701 & 590 / 643 & $+6.6\pp$ \\
 No chunk repeat padding & 721 / 673 & 599 / 611 & $+1.5\pp$ \\
 Default unanchored (LR $5{\times}10^{-5}$) & 720 / 698 & 569 / 626 & $+7.1\pp$ \\
 \textbf{Anchored + 40-step delay (\texttt{pi0Ea40})} & \textbf{750} & \textbf{693} & \textbf{$+7.4\pp$ vs.\ Base} \\
 \bottomrule
 \end{tabular}
 \caption{\textbf{$\pio$ LoRA hyperparameter ablations (Base: $A{=}755$, $F{=}634$).} Unanchored attainment loss persists across all four variations until teacher-action anchoring and $+40$-step delay are applied.}
 \label{tab:lora_hparams}
\end{table}

\paragraph{Full negative-boundary audit for blind mid-episode resampling.}
Finally, Table~\ref{tab:negative_correction} records all 3,320 live rollouts testing whether the same low-cost runtime monitoring interface can repair \emph{pre-goal} failures via blind mid-episode chunk resampling or heuristic $z$-lifts. In sharp contrast to post-success stopping (\texttt{S2}: $20$ rescues vs.\ $2$ harms, $10{:}1$ ratio), every blind resampling and lift intervention trades rescues and harms near $1{:}1$ across both Primary and Confirm splits (net $-1.25\pp$ to $+0.88\pp$), confirming that preserving already-completed states is fundamentally easier than synthesizing corrective manipulation without a recovery policy.

\begin{table}[htbp]
 \centering
 \small
 \setlength{\tabcolsep}{6pt}
 \begin{tabular}{llrrr}
 \toprule
 \textbf{Model / Split ($n$)} & \textbf{Intervention} & \textbf{Rescues / Harms} & \textbf{Net} & \textbf{$\Delta$} \\
 \midrule
 \multirow{3}{*}{\texttt{pi0Ec} Primary (800)}
 & \texttt{S2} (stop only) & 20 / 2 & \textbf{+18} & $+2.25\pp$ \\
 & Resample @ $t{=}80$ & 39 / 35 & +4 & $+0.50\pp$ \\
 & \texttt{S2 + kNN} vs.\ \texttt{S2} & 4 / 4 & 0 & $+0.00\pp$ \\
 \midrule
 \texttt{pi0Ec} Confirm (800) & Resample @ $t{=}80$ & 37 / 40 & $-3$ & $-0.38\pp$ \\
 \texttt{pi0Ea40} Primary (800) & Resample @ $t{=}80$ & 27 / 20 & $+7$ & $+0.88\pp$ \\
 \texttt{pi0Ea40} Confirm (320) & Resample @ $t{=}80$ & 12 / 16 & $-4$ & $-1.25\pp$ \\
 \midrule
 \multirow{3}{*}{\texttt{pi0Ea40} dev (120)}
 & Mid-burst resample & 1 / 0 & $+1$ & $+0.83\pp$ \\
 & Mid gentle $z$-lift & 1 / 1 & $0$ & $+0.00\pp$ \\
 & Stall-triggered lift & 1 / 1 & $0$ & $+0.00\pp$ \\
 \bottomrule
 \end{tabular}
 \caption{\textbf{Full negative-boundary audit for blind mid-episode chunk resampling and heuristic $z$-lifts ($3{,}320$ rollouts on fine-tuned $\pio$).}}
 \label{tab:negative_correction}
\end{table}

\end{document}